\pdfoutput=1

\documentclass[10pt,twocolumn,letterpaper]{article}

\usepackage[pagenumbers]{cvpr} %

\usepackage{tikz}
\usetikzlibrary{arrows.meta,calc}
\usepackage{pgfplots}
\pgfplotsset{compat=1.18}
\usepgfplotslibrary{groupplots}

\usepackage{microtype}

\usepackage{booktabs,multirow}
\usepackage{xcolor}
\definecolor{gain}{HTML}{008300}
\newcommand{\sd}[1]{{\scriptsize\textcolor{gray}{$\pm$#1}}}
\newcommand{\up}[1]{\textcolor{gain}{+#1}}

\definecolor{cvprblue}{rgb}{0.21,0.49,0.74}
\usepackage[pagebackref,breaklinks,colorlinks,allcolors=cvprblue]{hyperref}
\usepackage{algorithm}
\usepackage{algpseudocode}

\title{Occam's Radar: Relaxed Spectral Point Clouds for Unified Radar Perception}

\author{Hamza Alsharif \qquad Gijs Dubbelman\\
Eindhoven University of Technology\\
{\small \texttt{\{h.s.f.alsharif, g.dubbelman\}@tue.nl}}
}

\begin{document}
\maketitle
\begin{abstract}

Input representations for radar perception are poorly suited to deep learning.
Dense spectral tensors are voluminous, rarely exist in full on the radar chip, differ between sensors, and have driven architectures tailored to one input form and sensor.
Conventional radar point clouds avoid these problems, but the strict, classical constant false alarm rate (CFAR) thresholds behind them discard information that learning could exploit.
We argue that the processing chain producing them is a better basis for radar perception than dense tensors, as long as it is relaxed for learning.
Using recently proposed spectral point clouds, we study how far range-Doppler (RD) and angle selection can be relaxed on \mbox{K-Radar} and RADIal.
From this study, we derive principles for generating inputs for learning-based, unified radar perception, which let the network rather than the chain decide which returns matter.
We find that the RD map needs no threshold, as detection improves well past the conventional operating point and holds up to the full map, whereas it peaks at a handful of top-$k$ angles per RD cell.
The resulting relaxed spectral point clouds need neither CFAR nor per-sensor tuning.
With an off-the-shelf detector, they outperform both conventional point clouds and methods built on dense tensors, setting a new state of the art on every metric of both datasets with $5$ to $29\times$ less storage than dense tensors.
Since they take one form for every radar, we also train, to our knowledge, the first detector on spectral data from two different radars, and it is on par with per-dataset detectors.

\end{abstract}    
\section{Introduction}
\label{sec:intro}

\begin{figure}[t]
  \centering
  \input{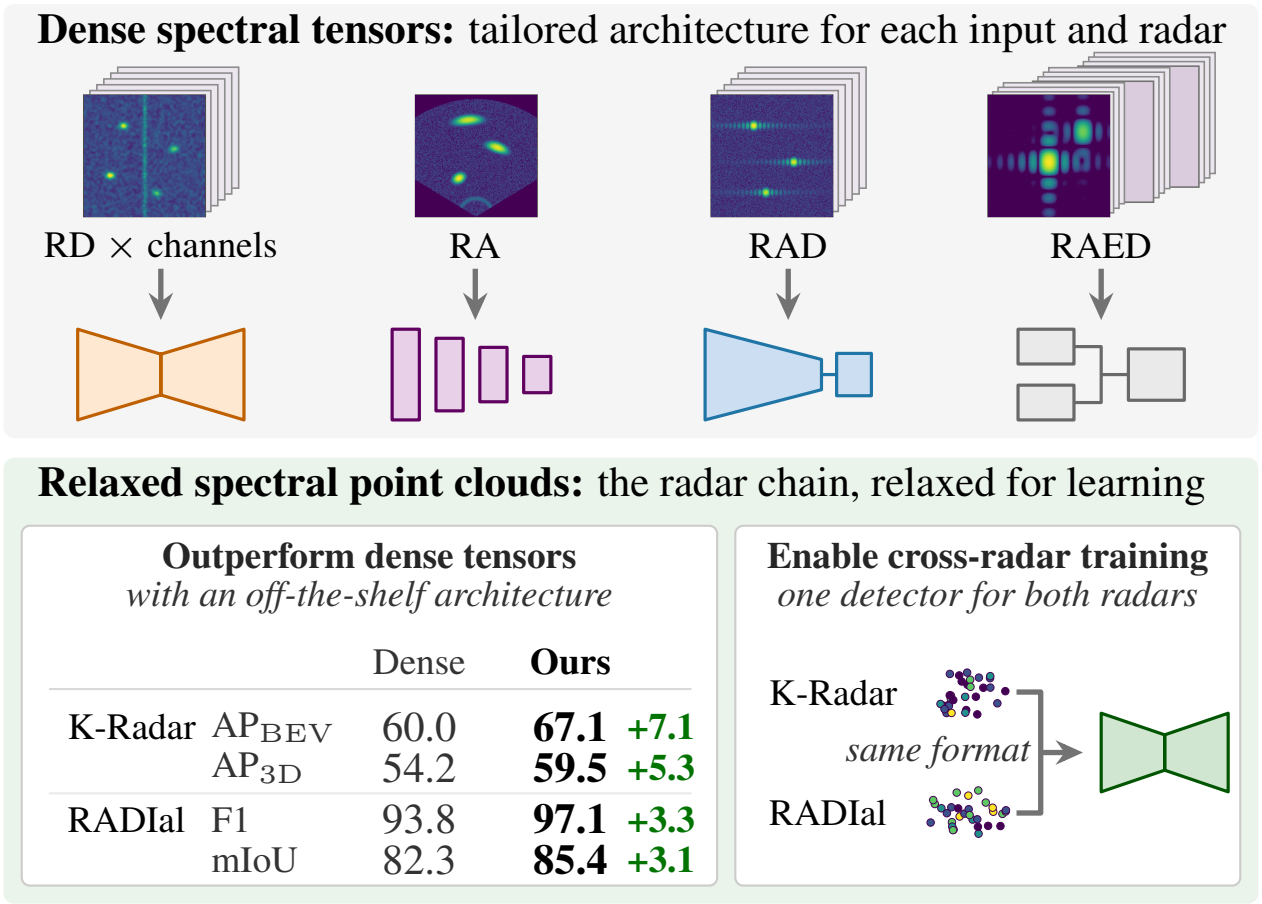}
  \caption{\textbf{Relaxing the radar chain beats dense tensors, with one input form for every radar.} Dense tensors combine range (R), Doppler (D), azimuth (A) and elevation (E) in many forms, and methods built on them tailor an architecture to each.
  With an off-the-shelf detector, relaxed spectral point clouds~(\cref{fig:pipeline}) outperform the best method on dense tensors for each metric~\cite{rade_net_2026,sparseradnet2024,transradar2024}~(\cref{tab:sota_comparison}) with $5$ to $29\times$ less storage, and one detector trained on both radars performs on par with per-dataset detectors~(\cref{tab:joint}).}
  \label{fig:teaser}
\end{figure}

Radar is gaining popularity for perception in autonomous vehicles, as it works in adverse weather where cameras and LiDARs degrade, and measures Doppler velocity directly.
Yet the community has not converged on how radar data should be represented as input to a neural network.

Radar inputs come from the radar processing chain, which turns the received signal into a point cloud.
Fourier transforms of the signal give a range-Doppler (RD) map per receiver channel, whose cells hold the power that objects, or targets, reflect at each range and radial velocity.
The chain keeps only the RD cells that pass a constant false alarm rate (CFAR) threshold~\cite{richards2010principles}, beamforms each across the channels into an angle spectrum, and keeps its strongest angle as one point.
Most radars output only these points.
Several datasets instead record the raw signal and release the spectra before this selection~\cite{carrada2021, cruw2021, RADIal2022, kradar2022}, such as per-channel RD maps or range-angle-Doppler tensors synthesized by beamforming every RD cell.
We refer to these representations as dense spectral tensors, or dense tensors for short.

\begin{figure}[t]
  \centering
  \input{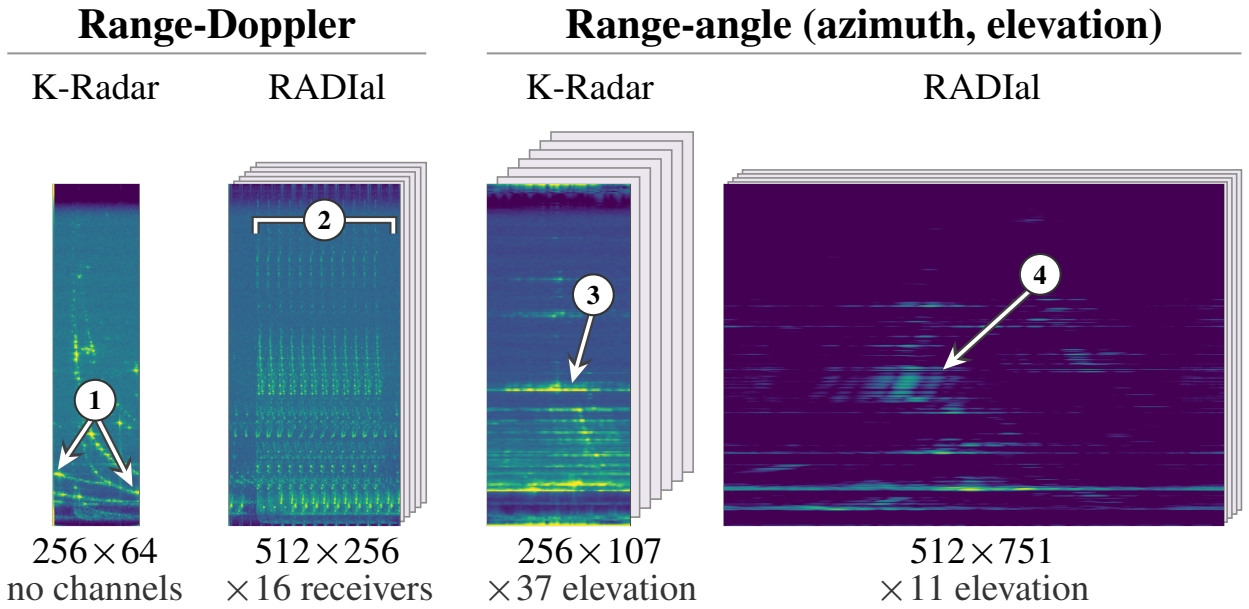}
  \caption{\textbf{Dense spectral tensors differ structurally from one radar to another.}
    (1)~K-Radar's low maximum unambiguous velocity aliases reflections around the Doppler axis, (2)~RADIal's DDMA scheme repeats each target across Doppler, and (3,~4)~the two radars' range-angle maps differ in their sidelobe structure.}
  \label{fig:spectra}
\end{figure}

Since CFAR was designed for classical processing, where false alarms are costly, the chain discards weak returns below the threshold and keeps only one angle per RD cell.
As a result, methods built on conventional point clouds~\cite{smurf_2024,maffnet_2025,gqn_2026} work with much less information than the radar spectra contain.
Methods built on dense tensors~\cite{transradar2024,sparseradnet2024,erase_net_2023} keep this information, but face two major drawbacks.
First, a dense tensor frame can be tens to hundreds of megabytes large, which makes large-scale data collection and storage expensive.
For this reason, radar chips rarely store dense tensors in full, so models trained on them cannot run on most deployed radars.
Second, dense tensors differ between radars in their dimensions, waveform artifacts, and sidelobe structure~(\cref{fig:spectra}).
Hence, methods tailor their architectures to one input form per sensor, splitting a 4D tensor into 2D views with separate branches~\cite{transradar2024,mvrss2021}, learning the angle transform implicitly from per-channel RD maps~\cite{RADIal2022, sparseradnet2024}, or projecting the tensor along different axes~\cite{rade_net_2026}.
Each resulting model is tied to one input form of one sensor.

Spectral point clouds~\cite{spectral_pcl_2026} instead build on the chain and recover part of the discarded information through hand-crafted enrichment.
They have been shown to rival dense tensors, but only on RADIal~\cite{RADIal2022}, and keep the chain's CFAR threshold and a single angle per RD cell.
Yet a neural network learns from data which returns matter, so it may tolerate far more noise in exchange for weak returns that improve its performance.
It could therefore benefit from relaxing the chain, \ie, loosening its RD and angle thresholds, up to the point before the added noise outweighs the beneficial weak returns.
Since spectral point clouds take the same form for any radar, they could also let datasets from different radars be pooled into one larger training set.
This raises two questions. (1)~\textit{How far can the RD and angle thresholds be relaxed before a network stops benefiting, and why?} And (2)~\textit{Can a single model be trained on spectral point clouds from different radars?}

We answer both questions on K-Radar~\cite{kradar2022} and RADIal~\cite{RADIal2022}, two datasets recorded with very different radars.
To answer (1), we vary how much of the RD map and of each angle spectrum the chain retains, under CFAR and global thresholds, and train a fixed off-the-shelf detector from scratch on each configuration, so that differences reflect the representation alone.
We find that the RD map needs no threshold, whereas more than a handful of angles per RD cell degrade a detector's performance.
To explain why, we measure how targets spread in each domain.
We observe that targets are compact in RD, so the cells that a relaxed threshold adds are mostly weak returns or clutter, which the detector tells apart by their spectral features.
In angle, conventional beamforming smears targets over many cells, so beyond a handful, extra angles only blur where each target is.
We condense these findings into a few principles for generating radar inputs for learning, which let the network rather than the chain decide which returns matter.
These principles eliminate the need for CFAR, hand-crafted enrichment, and per-sensor tuning.
We call spectral point clouds generated this way \textit{relaxed spectral point clouds}.
Finally, to answer (2), we train one detector jointly on both datasets and find that it performs on par with per-dataset detectors.

With an off-the-shelf detector, relaxed spectral point clouds set a new state of the art in detection and free-space segmentation, ahead of the best method on dense tensors by $7.1$ AP$_{\mathrm{BEV}}$ and $5.3$ AP$_{\mathrm{3D}}$ on K-Radar, and by $3.3$ F1 and $3.1$ mIoU on RADIal, while storing $5$  to $29\times$ less than dense tensors~(\cref{fig:teaser,tab:sota_comparison}).
The radar processing chain, relaxed for learning, is thus a better basis for unified radar perception than dense tensors.
Our contributions are as follows:
\begin{itemize}
    \item We systematically study how far the radar processing chain's thresholds can be relaxed, and derive a set of principles for generating radar inputs for learning, which we explain by how targets spread in RD and in angle.
    \item We show that relaxed spectral point clouds set a new state of the art on K-Radar and RADIal across all metrics, outperforming methods built on dense tensors with $5$ to $29\times$ lower storage, \textit{without introducing a new architecture}.
    \item We train, to our knowledge, the first detector on spectral data from two different radars, and show that it performs on par with per-dataset detectors.
\end{itemize}

\section{Related Work}
\label{sec:related_work}

\paragraph{Radar datasets.}
A number of datasets release dense spectral data~\cite{carrada2021, cruw2021, RADIal2022, kradar2022, raddet2021, cruw3d_2024, lim2021radical, madani2022radatron, radelft2024, Huang_2025_ICCV}, while most provide only the processed point clouds that radars output~\cite{RadarScenes2021, tj4radset2022, VoD2022, truckdrive2026, fent2024man, zhang2025dual, caesar2020nuscenes, bijelic2020seeing, pointilism2020, aimotive2023, dsert_roll2026, nvidia2025physicalai, zenseact2023, v2xradar2025, omnihd_scenes2026, lradset2025, kitscenes2026, msu4s_2024}.
Among the former, K-Radar~\cite{kradar2022} and RADIal~\cite{RADIal2022} are, to our knowledge, the only datasets that jointly provide full spectra from a high-resolution imaging radar and object annotations suitable for benchmarking detection, and the two employ very different sensors.
Others release raw or spectral data from low-resolution single-chip radars~\cite{raddet2021,carrada2021,Huang_2025_ICCV}.

\paragraph{Learning-based radar perception.}
A few methods propose learning on ADC measurements~\cite{adcnet2023, raven2026, tfftradnet2023} or on the RD spectrum retained per receiver channel~\cite{RADIal2022,sparseradnet2024}, though the majority focus on the range-azimuth-Doppler cube, commonly decomposed into 2D views that feed separate branches~\cite{marss2026, transradar2024, mvrss2021, peakconv2023, ramp_cnn2021}.
These methods share the drawbacks discussed in~\cref{sec:intro}, with architectures tailored to their input.
To our knowledge, each of these models is trained for a single sensor, even when the method is evaluated on several datasets.
Point cloud methods are far more popular, since point cloud datasets are more common and off-the-shelf 3D object detectors apply directly~\cite{pointpillars_2019, centerpoint_2021, voxelnext_2023}.
Most fuse radar with camera~\cite{r4det_2026, rags_2026, rpgfusion_2026, cvfusion_2025, rtcdistill_2025, racformer_2025, riccardo_2025, imkd_2026, rcbevdet_2024, rcm_fusion_2024, hgs_fusion_2025}, while only a few operate on radar alone~\cite{sd4r_2025, smurf_2024, radarpillars_2024, maffnet_2025, gqn_2026}, which is the setting we target.

\paragraph{Detection on K-Radar and RADIal.}
On K-Radar, the dataset authors proposed RTNH~\cite{kradar2022}, a 3D sparse convolutional backbone on point clouds extracted from the dataset's range-azimuth-elevation-Doppler (RAED) tensors.
The extraction averages out the Doppler dimension and interpolates the result onto a 3D Cartesian grid, and a follow-up work~\cite{enhanced_kradar_2023} keeps the top-$N\%$ cells of this cube by power.
Both discard the RD-domain structure that our sweeps show is worth retaining~(\cref{tab:rd_sweep}).
CenterRadarNet~\cite{centerradarnet_2024} instead trains a detector on the dense Cartesian cube, and RADE-Net~\cite{rade_net_2026} max-projects the RAED tensor along the Doppler and elevation axes.
On RADIal~\cite{RADIal2022}, the dataset authors proposed FFTRadNet, which takes per-receiver RD maps, learns the angle transform implicitly and predicts both object detections and free-space segmentation. 
T-FFTRadNet~\cite{tfftradnet2023} starts one step earlier, from raw ADC samples.
TransRadar~\cite{transradar2024} reduces its multi-view design for CARRADA~\cite{carrada2021} to a single-view backbone inside FFTRadNet.
Closest to our question, SparseRadNet~\cite{sparseradnet2024} learns end-to-end which RD peaks to keep, whereas we measure the effect of that selection directly.\looseness=-1

\paragraph{Unifying radar perception.}
In vision, foundation models such as DINOv3~\cite{dinov3_2025} and SAM~3~\cite{sam3_2026} are trained on large, pooled datasets and fine-tuned for many downstream tasks.
Such pooling relies on inputs that share one format across all sources, which dense tensors lack~(\cref{fig:spectra}).
The closest radar counterpart, GRT~\cite{Huang_2025_ICCV}, is trained on raw data from a single-chip radar and predicts 3D occupancy and semantic segmentation, but its input is tied to one sensor's data format.
Spectral point clouds~\cite{spectral_pcl_2026} take the same form for any radar and so remove the structural barrier to training across sensors.
On RADIal~\cite{RADIal2022}, their detection performance kept improving as the CFAR threshold was lowered to retain up to about half of the RD map.
They keep CFAR selection with one angle per peak and have only been evaluated on RADIal~\cite{RADIal2022}.
Whether the benefits of their enrichment carry over to other sensors is also unknown.
We relax both thresholds of the chain they build on, evaluate the result on two very different radars, and train a single detector jointly across both.

\section{Method}
\label{sec:method}

\begin{figure*}[t]
  \centering
  \input{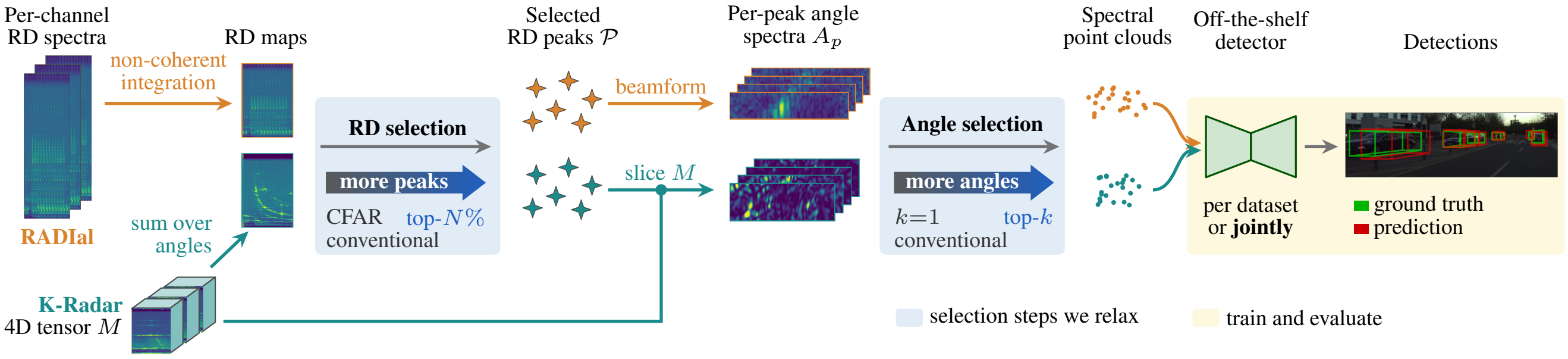}
  \caption{\textbf{Relaxed spectral point cloud generation.}
    Each dataset passes through the same chain separately, and K-Radar enters it later because its released tensor is already beamformed~(\cref{sec:datasets}).
    Since the resulting point clouds take one form, one detector can be trained on each dataset alone or jointly on both~(\cref{sec:joint}).
    Detections are projected onto the camera image for display only.
    }
  \label{fig:pipeline}
\end{figure*}

We start from the conventional radar processing chain rather than dense spectral tensors~(\cref{sec:chain}), and relax its thresholds for learning~(\cref{sec:design_space,fig:pipeline}).
We keep the rest of the chain unchanged, so that any radar running it can produce these point clouds, and any change in performance comes from the relaxed thresholds.
K-Radar and RADIal enter the chain at different stages~(\cref{sec:datasets}), and the resulting point clouds share one form, letting us train a single detector on both~(\cref{sec:joint}).

\subsection{Radar processing chain}
\label{sec:chain}

A range FFT over the fast-time samples of each chirp and a Doppler FFT over the chirps yield one RD map per virtual channel of the MIMO array.
Let $R \in \mathbb{C}^{N_\mathrm{v} \times N_r \times N_d}$ denote this complex RD spectrum with $N_\mathrm{v} = N_\mathrm{tx}N_\mathrm{rx}$ virtual channels, formed by $N_\mathrm{tx}$ transmitters and $N_\mathrm{rx}$ receivers, and $N_r$ range bins and $N_d$ Doppler bins.
$R$ is integrated non-coherently across virtual channels to raise the signal-to-noise ratio (SNR), giving the RD power map
\begin{equation}
    P(r, d) = \Big(\sum_{i=0}^{N_\mathrm{v} - 1}\bigl|R(i, r, d)\bigr|\Big)^2.
    \label{eq:inc_integr}
\end{equation}
Peaks are selected on $P$ with CFAR, which estimates the local noise floor $\hat{\mu}(r,d)$ at each cell from a surrounding reference window, excluding a guard region.
For a threshold $\tau$, the retained peaks are
\begin{equation}
    \mathcal{P}(\tau) = \Big\{(r, d) : \frac{P(r, d)}{\hat{\mu}(r, d)} > \tau\Big\}.
    \label{eq:snr_test}
\end{equation}
Radars differ in how they estimate the angles of these peaks, and the simplest approach is beamforming on the virtual array.
For a peak $p = (r_p, d_p) \in \mathcal{P}$, the snapshot ${v_p = R(:, r_p, d_p) \in \mathbb{C}^{N_\mathrm{v}}}$ collects its values across the virtual array.
Let $b(a, e)\in \mathbb{C}^{N_\mathrm{v}}$ denote the array response for the $(a, e)$-th direction of a grid of $N_a$ azimuth and $N_e$ elevation directions.
Conventional beamforming correlates the snapshot with each of these responses:
\begin{equation}
A_p(a, e) = \bigl|b(a,e)^{\mathsf{H}} v_p \bigr|.
\label{eq:angle_spec}
\end{equation}
This yields one azimuth-elevation angle spectrum $A_p \in \mathbb{R}^{N_a \times N_e}$ per peak.
Angles are thus computed only for peaks in $\mathcal{P}$, and each $A_p$ can be reduced to points once computed, so the full range-Doppler-angle tensor is never stored.
A conventional point cloud uses a strict $\tau$ and the strongest direction of each $A_p$, giving one point per peak.

\subsection{Design space}
\label{sec:design_space}

Conventional radar point clouds keep very little of the spectrum, since false alarms must stay rare, whereas dense tensors keep all of it and leave the network to sort out what matters.
We explore the space between these extremes along four dimensions, namely (1)~how many RD peaks are retained, (2)~whether they are selected with a local or global threshold, (3)~how many angles are kept per peak, and (4)~whether hand-crafted enrichment is added to each point.
The first three relax the chain itself, whereas the fourth extends it.
Relaxed spectral point clouds loosen both thresholds and replace CFAR with global top-$N\%$ and top-$k$ selection.
They admit weaker returns along with far more noise and let the network rather than the chain decide which returns matter.
Sweeping these dimensions yields our principles~(\cref{sec:design_exploration}).

\paragraph{Selection.}
For local thresholding we use order statistic CFAR (OS-CFAR)~\cite{oscfar_1983}, which takes the median of the reference window as $\hat{\mu}$.
We compare it with a global top-$N\%$ threshold, which keeps the $m = \lfloor \tfrac{N}{100} N_r N_d \rfloor$ strongest RD cells, so that at $N{=}100\%$ every RD cell is a peak,
\begin{equation}
    \mathcal{P}(N) = \Big\{(r, d) : P(r, d) \geq P_{[m]}\Big\},
    \label{eq:rd_topn}
\end{equation}
where $X_{[m]}$ is the $m$-th largest value of $X$.
Angles are selected per peak likewise, with OS-CFAR on $A_p$, which keeps a variable number of directions, or by top-$k$ selection,
\begin{equation}
    \mathcal{Q}_p(k) = \Big\{(a, e) : A_p(a, e) \geq A_{p,[k]}\Big\}.
    \label{eq:angle_topk}
\end{equation}
Each retained pair of a peak and a direction becomes one point, carrying its range, azimuth, elevation, Doppler, and spectral value $A_p(a, e)$.

\paragraph{Enrichment.}
Enrichment recovers spectral information that selection discards, through hand-crafted rules that add extra points or extra per-point features.
Unlike top-$N\%$ and top-$k$ selection, which rank cells by their value, such rules fix their extent in bins of the sensor's grid and must therefore be set per sensor.
We evaluate the full enrichment of~\cite{spectral_pcl_2026}, which adds both points and features after RD selection with one angle per peak, with the sizes given in~\cref{sec:datasets}.
RD neighborhood enrichment adds every cell within an $n_r \times n_d$ window around each peak to $\mathcal{P}$, so extended targets contribute more points.
Angle-spectrum enrichment partitions each $A_p$ into $s_a \times s_e$ angular sectors and attaches the maximum of each sector to the points of peak $p$ as additional features.

\begin{table*}[t]
\small
\centering
\setlength{\tabcolsep}{6pt}
\begin{tabular}{@{}llccccc@{\hspace{14pt}}ccccc@{}}
\toprule
& & \multicolumn{5}{c}{K-Radar} & \multicolumn{5}{c}{RADIal} \\
\cmidrule(lr){3-7} \cmidrule(l){8-12}
& & \multicolumn{2}{c}{Sedan} & \multicolumn{2}{c}{Bus or Truck} & & & & & & \\
\cmidrule(lr){3-4} \cmidrule(lr){5-6}
Method & Input & AP$_{\mathrm{BEV}}$ & AP$_{\mathrm{3D}}$ & AP$_{\mathrm{BEV}}$ & AP$_{\mathrm{3D}}$ & MB$\downarrow$ & AP & AR & F1 & mIoU & MB$\downarrow$ \\
\midrule
Cube-extracted~\cite{enhanced_kradar_2023} + RTNH~\cite{kradar2022} & Points & 61.4 & \underline{55.6} & \underline{49.3} & \underline{40.1} & 2.4 & -- & -- & -- & -- & -- \\
CenterRadarNet~\cite{centerradarnet_2024} & Dense & 58.7 & 53.1 & 41.5 & 33.7 & 60.0 & -- & -- & -- & -- & -- \\
RADE-Net~\cite{rade_net_2026} & Dense & 60.0 & 54.2 & 40.8 & 33.6 & 11.1 & -- & -- & -- & -- & -- \\
\midrule
FFTRadNet~\cite{RADIal2022} & Dense & -- & -- & -- & -- & -- & 94.3 & 86.2 & 90.1 & 77.8 & 16.8 \\
T-FFTRadNet~\cite{tfftradnet2023} & Dense & -- & -- & -- & -- & -- & 88.6 & 88.3 & 88.4 & 79.6 & 16.8 \\
TransRadar~\cite{transradar2024}$^{\ast}$ & Dense & -- & -- & -- & -- & -- & 94.9 & 90.9 & 92.9 & \underline{82.3} & 16.8 \\
SparseRadNet~\cite{sparseradnet2024}$^\ast$ & Dense & -- & -- & -- & -- & -- & \underline{96.0} & 91.8 & 93.8 & 78.5 & 16.8 \\
\midrule
Conventional + RTNH & Points & \underline{62.9} & 55.1 & 46.3 & 38.0 & \textbf{0.03} & 94.9 & \underline{95.8} & \underline{95.3} & \underline{82.3} & \textbf{0.02} \\
Relaxed (ours) + RTNH & Points & \textbf{67.1} & \textbf{59.5} & \textbf{51.9} & \textbf{41.1} & \underline{2.1} & \textbf{96.9} & \textbf{97.2} & \textbf{97.1} & \textbf{85.4} & \underline{1.3} \\
\bottomrule
\end{tabular}
\caption{\textbf{Comparison with state-of-the-art methods.}
The off-the-shelf RTNH on relaxed spectral point clouds sets a new state of the art on all four K-Radar metrics and on both detection and segmentation for RADIal.
Conventional point clouds use OS-CFAR at about $10\%$ of the RD map with one angle per peak, and relaxed point clouds keep the full RD map with $k{=}8$ angles per peak.
Input marks whether a method takes dense tensors or a point cloud, and MB is its stored float32 input per frame before region-of-interest cropping.
RADIal mIoU measures free-space segmentation within $50$\,m, for which all models are trained separately.
Results with three further detectors are in~\cref{S-sec:supp_detectors}.
All results are our re-runs under a common evaluation setup, except those marked with $^\ast$, which are taken from~\cite{sparseradnet2024}.
Dashes mark methods inapplicable to the corresponding dataset, and bold and underline mark the best and second-best results.\looseness=-1}
\label{tab:sota_comparison}
\end{table*}

\subsection{Dataset-specific treatment}
\label{sec:datasets}

K-Radar~\cite{kradar2022} releases a beamformed power tensor without per-channel data, whereas RADIal~\cite{RADIal2022} releases complex RD maps per receiver.
The two datasets therefore enter the chain of~\cref{sec:chain} at different stages, and we recover the RD map and per-peak angle spectra differently for each.

\paragraph{K-Radar.}
Since the tensor $M \in \mathbb{R}^{N_r \times N_d \times N_a \times N_e}$ already contains the angle spectrum of every RD cell, we obtain the RD map by summing it over the angular dimensions, $P(r, d) = \sum_{a, e} M(r, d, a, e)$, and take $A_p = {M(r_p, d_p, :, :)}$ for each peak.
As K-Radar's low maximum unambiguous velocity causes frequent Doppler aliasing~(\cref{fig:spectra}), we leave Doppler out of its point features in the sweeps.
Enrichment uses a $5{\times}3$ RD window and five azimuth sectors, adapting the RADIal setting of~\cite{spectral_pcl_2026} to K-Radar's grid.

\paragraph{RADIal.}
RADIal's radar multiplexes its transmitters with DDMA, so each receiver's RD map contains each target $N_\mathrm{tx}$ times at shifted Doppler bins~(\cref{fig:spectra}).
We integrate the $N_\mathrm{rx}$ receiver maps, fold the Doppler axis so RD selection operates on a reduced map, and recover the true Doppler of each peak~(\cref{S-sec:supp_ddma}).
The snapshot $v_p$ of each peak is gathered from its $N_\mathrm{tx}$ Doppler-shifted copies across all receivers, giving $N_\mathrm{v} = 192$ virtual channels, and $b(a, e)$ is taken from the dataset's calibration matrix.
Enrichment follows~\cite{spectral_pcl_2026}, with a $3{\times}3$ RD window and $32$ azimuth sectors.

\subsection{Joint training}
\label{sec:joint}
We train RTNH~\cite{kradar2022} on K-Radar and RADIal together, with the same point cloud configuration on both datasets.
We keep Doppler (in m/s) for both datasets, so that their points share one feature set.
We use K-Radar's 3D box labels to generate 2D BEV occupancy grid labels matching RADIal's format, so that RTNH's encoder is trained on both datasets with the detection head and loss of FFTRadNet~\cite{RADIal2022}.
Each batch is split equally between the datasets with RADIal oversampled to match the frame count of K-Radar, so that every model sees each dataset it trains on equally often.
The per-dataset baselines share the model, input, labels, and training recipe.
Further details are in~\cref{S-sec:supp_joint}.

\section{Experiments}
\label{sec:experiments}

We first evaluate what spectral point clouds achieve, and then the principles behind them.
\cref{sec:sota} compares them with methods built on dense tensors and other radar point clouds, and~\cref{sec:joint_training} jointly trains a single detector on two different radars.
\cref{sec:design_exploration} then derives our principles from the design space of~\cref{sec:design_space}, and~\cref{sec:target_analysis} explains why they hold.

\subsection{Implementation details}
\label{sec:impl}

We follow standard evaluation on K-Radar~\cite{kradar2022} and RADIal~\cite{RADIal2022}, reporting the average precision (AP) and F1 score respectively, and mIoU for free-space segmentation on RADIal.
Our sweeps keep one off-the-shelf detector fixed per dataset, RTNH~\cite{kradar2022} on K-Radar and the PointPillars~\cite{pointpillars_2019} variant of~\cite{spectral_pcl_2026} on RADIal, and every RADIal model uses the detection or free-space head of FFTRadNet~\cite{RADIal2022}, trained separately for each task.
On K-Radar we use the Sedan and Bus/Truck classes of the version $2.1$ labels with the revised protocol of the dataset authors, over a region of interest of $x \in [0, 72]$\,m, $y \in [-16, 16]$\,m and $z \in [-2, 7.6]$\,m, wider and more challenging than in prior work.
We re-run all baselines in this setting.
Our K-Radar sweeps report Sedan AP$_\mathrm{BEV}$ at confidence and IoU thresholds of $0.3$.
The conventional point cloud uses OS-CFAR at the operating point that retains about $10\%$ of the RD map, with one angle per peak.
Our relaxed point cloud keeps the full RD map, which removes the RD threshold and leaves nothing to tune per radar.
The full map is the best RD density, or within $0.4$ points of it, for both selection rules on both datasets~(\cref{tab:rd_sweep}).
On the full map, it keeps $k{=}8$ angles per peak, the best setting of the angle sweep on K-Radar, and any $k$ from $4$ to $16$ performs within one point of the best on both datasets~(\cref{tab:angle_sweep}).
All results are medians over five runs, with all metrics of a table row taken from the run with the median primary metric, Sedan AP$_\mathrm{BEV}$ on K-Radar and F1 on RADIal.
The standard deviation across runs averages $0.77$ AP on K-Radar and $0.64$ F1 on RADIal.
Details are in~\cref{S-sec:supp_training}.

\subsection{Stronger representation}
\label{sec:sota}

\cref{tab:sota_comparison} compares spectral point clouds against methods built on dense tensors and against other radar point clouds.\footnote{Methods we leave out are discussed in~\cref{S-sec:supp_excluded}.}
Among the latter, the cube-extracted point cloud of~\cite{enhanced_kradar_2023} keeps the strongest cells of a Doppler-averaged Cartesian cube interpolated from K-Radar's tensor, and we report it at the best density of a sweep given in~\cref{S-sec:supp_cube}.
Without introducing a new architecture, relaxed spectral point clouds with RTNH set a new state of the art on all four K-Radar metrics and on RADIal, reaching $67.1$ Sedan AP$_{\mathrm{BEV}}$ against $61.4$ for RTNH on the cube-extracted point cloud, $97.1$ F1 against $93.8$ for SparseRadNet~\cite{sparseradnet2024}, and $85.4$ mIoU in free-space segmentation against $82.3$ for TransRadar~\cite{transradar2024}.
These margins do not depend on the angle setting, as every top-$k$ setting in~\cref{tab:angle_sweep} exceeds the cube-extracted point cloud by at least $4.3$ AP.
Relaxing the chain gains $4.2$ Sedan AP$_{\mathrm{BEV}}$, $1.8$ F1, and $3.1$ mIoU over the conventional point cloud with the same detector, and this gain is not specific to RTNH.
Across four detectors~(\cref{S-sec:supp_detectors}), PointPillars~\cite{pointpillars_2019}, CenterPoint~\cite{centerpoint_2021}, VoxelNeXt~\cite{voxelnext_2023} and RTNH, it ranges from $0.4$ to $4.2$ AP and from $1.1$ to $2.0$ F1, and on relaxed point clouds every one of them outperforms all methods built on dense tensors in Sedan AP$_{\mathrm{BEV}}$ and F1.
At the stricter IoU of $0.5$, relaxed point clouds remain ahead on all four K-Radar metrics, and their gain over the conventional point cloud grows to $6.0$ Sedan AP$_{\mathrm{BEV}}$~(\cref{S-sec:supp_iou}).

Relaxed point clouds also need $5$ to $29\times$ less storage than the dense inputs on K-Radar and $13\times$ less on RADIal~(\cref{tab:sota_comparison}).
This is the size of our best setting, and with one angle per RD cell they need only $0.26$\,MB on K-Radar and still reach $65.7$ Sedan AP$_{\mathrm{BEV}}$~(\cref{tab:angle_sweep}), ahead of every other method in~\cref{tab:sota_comparison}.

\subsection{Joint training}
\label{sec:joint_training}

\cref{tab:joint} compares RTNH trained jointly on both radars, in the unified label space~(\cref{sec:joint}), against RTNH trained on each dataset alone, for the conventional and relaxed point clouds.
All models are evaluated with RADIal's official F1, so their K-Radar scores are not comparable to the AP of~\cref{tab:sota_comparison}.

\paragraph{One detector serves both radars.}
With relaxed point clouds, the joint model is on par with each dedicated model, scoring $1.2$ higher on K-Radar and $1.0$ lower on RADIal, consistently across runs.
On RADIal this means $25$ more false alarms over $1{,}035$ frames and $6$ more missed vehicles of $1{,}260$, while on K-Radar the joint model produces $1{,}263$ fewer false alarms and finds $102$ more vehicles.
Each dedicated model instead degrades sharply on the radar it was not trained on, to $33.0$ F1 on K-Radar and $64.3$ F1 on RADIal.
A single model thus replaces both and gains $16.3$ F1 on average over the better of the two.
On RADIal, it also outperforms every prior method in~\cref{tab:sota_comparison}.

\paragraph{Relaxing the chain strengthens joint training.}
Conventional point clouds can be trained jointly as well, since they share the point cloud form, but relaxing the chain makes the joint model stronger by $3.6$ F1 on K-Radar and $3.1$ F1 on RADIal.
It also shrinks the in-domain drop of joint training on RADIal to $1.0$ F1, against $2.3$ F1 for conventional point clouds, while the gain on K-Radar is $1.2$ for both.
The spectral information retained by relaxing the chain thus benefits a shared detector at least as much as a dedicated one.

\begin{table}[tb]
  \centering
  \small
  \setlength{\tabcolsep}{3.4pt}
  \begin{tabular}{@{}ll ccc c@{}}
    \toprule
    & & \multicolumn{3}{c}{F1 on test set $\uparrow$} & \\
    \cmidrule(lr){3-5}
    Points & Train & K-Radar & RADIal & Avg. & $\Delta$ \\
    \midrule
    \multirow{3}{*}{Conventional}
      & K-Radar & 61.6\,\sd{0.5} & 70.5\,\sd{2.0} & 66.0 & -- \\
      & RADIal  & 22.4\,\sd{1.8} & \textbf{95.3}\,\sd{0.3} & 58.9 & -- \\
      & Joint   & \textbf{62.8}\,\sd{0.4} & 93.0\,\sd{0.5} & \textbf{77.9} & \up{11.9} \\
    \midrule
    \multirow{3}{*}{Relaxed (ours)}
      & K-Radar & 65.2\,\sd{0.8} & 64.3\,\sd{5.1} & 64.8 & -- \\
      & RADIal  & 33.0\,\sd{2.8} & \textbf{97.1}\,\sd{0.3} & 65.0 & -- \\
      & Joint   & \textbf{66.4}\,\sd{0.5} & 96.1\,\sd{0.5} & \textbf{81.3} & \up{16.3} \\
    \bottomrule
  \end{tabular}
  \caption{\textbf{Joint training across radars.} Standard deviations are over the five runs. The joint model is on par with the dedicated models, and relaxed point clouds make it stronger.  Avg.: mean F1 over both test sets. $\Delta$: gain of the joint model over the best single-dataset model in average F1.}
  \label{tab:joint}
\end{table}

\subsection{Principles for unified radar perception}
\label{sec:design_exploration}

We derive the principles by sweeping the design space of~\cref{sec:design_space} on both datasets, starting from the conventional point cloud.
The principles are to keep the RD map in full, or thin it with a global threshold instead of CFAR where a point budget requires, to keep a handful of angles per RD cell under beamforming, and to add information as extra points instead of hand-crafted enrichment.
They hold on both radars and eliminate the need for per-sensor tuning.

\begin{table}[tb]
\centering
\small
\setlength{\tabcolsep}{3.4pt}
\begin{tabular}{@{}c@{\hspace{6pt}}rcc@{\hspace{9pt}}rcc@{}}
\toprule
& \multicolumn{3}{c}{K-Radar (AP)} & \multicolumn{3}{c}{RADIal (F1)} \\
\cmidrule(lr){2-4} \cmidrule(l){5-7}
$N$\% & $\approx$Pts & Top-$N\%$ & OS-CFAR & $\approx$Pts & Top-$N\%$ & OS-CFAR \\
\midrule
10  & 1.6k  & 63.1 & 62.9 & 0.8k & 91.9 & 92.6 \\
15  & 2.5k  & 63.7 & 63.9 & 1.2k & 92.8 & 92.9 \\
30  & 4.9k  & 64.2 & 64.0 & 2.5k & 93.9 & 93.9 \\
40  & 6.6k  & 65.2 & 64.4 & 3.3k & 94.6 & 93.4 \\
50  & 8.2k  & 64.4 & 64.5 & 4.1k & 94.5 & 94.1 \\
60  & 9.8k  & 65.6 & 64.3 & 4.9k & 94.6 & 94.4 \\
75  & 12.3k & \textbf{65.8} & 64.3 & 6.1k & 94.3 & 93.7 \\
90  & 14.7k & 65.1 & 65.5 & 7.4k & \textbf{95.0} & 94.4 \\
100 & 16.4k & 65.7 & \textbf{65.7} & 8.2k & 94.6 & \textbf{94.6} \\
\bottomrule
\end{tabular}
\caption{\textbf{RD sweep with one angle per peak.}
Performance improves well past the conventional operating point and holds up to full density, where both selection rules keep the entire map.
Point counts are those of top-$N\%$, rounded to the nearest hundred, and OS-CFAR thresholds match each $N$ to within $1.6$ percentage points.
On RADIal, the RD map is the one after Doppler folding~(\cref{sec:datasets}).
Bold marks the best result within each column.}
\label{tab:rd_sweep}
\end{table}

\paragraph{The RD map needs no threshold.}
We sweep RD density with top-$N\%$ thresholding and OS-CFAR, starting from the conventional operating point and keeping only the strongest angle per peak ($k{=}1$)~(\cref{sec:impl,tab:rd_sweep}).
In contrast to the cube-extracted point cloud, whose performance saturates beyond $1\%$ of the cube~(\cref{S-sec:supp_cube}), detection keeps improving well past the conventional operating point.
At $N{=}100\%$, RTNH already outperforms the best cube-extracted configuration~(\cref{sec:sota}) with $9.1\times$ fewer points.
The trend is the same under both selection rules, and performance holds up to full density, so the RD map needs no threshold at all.

\begin{table}[tb]
\small
\centering
\setlength{\tabcolsep}{10pt}
\begin{tabular}{@{}ccc@{\hspace{16pt}}cc@{}}
\toprule
& \multicolumn{2}{c}{K-Radar (AP)} & \multicolumn{2}{c}{RADIal (F1)} \\
\cmidrule(lr){2-3} \cmidrule(l){4-5}
$N$\% & All & Coord. & All & Coord. \\
\midrule
10  & 63.1 & \textbf{57.6} & 91.9 & 88.6 \\
15  & 63.7 & 56.7 & 92.8 & 90.2 \\
30  & 64.2 & 55.7 & 93.9 & 91.6 \\
40  & 65.2 & 55.6 & 94.6 & \textbf{92.1} \\
50  & 64.4 & 54.3 & 94.5 & 91.6 \\
60  & 65.6 & 53.6 & 94.6 & 90.8 \\
75  & \textbf{65.8} & 53.3 & 94.3 & 90.5 \\
90  & 65.1 & 52.5 & \textbf{95.0} & 88.9 \\
100 & 65.7 & 52.6 & 94.6 & 89.7 \\
\bottomrule
\end{tabular}
\caption{\textbf{Spectral feature ablation on the RD sweep.}
\textit{All} keeps every point feature~(\cref{tab:rd_sweep}), and \textit{Coord.} keeps only the spatial coordinates.
Without spectral features, extra points soon hurt performance rather than help it.}
\label{tab:rd_ablation}
\end{table}

\paragraph{Spectral features make density usable.}
To analyze the benefit of extra RD peaks, we repeat the top-$N\%$ sweep with only each point's coordinates as input~(\cref{tab:rd_ablation}), dropping the spectral value on K-Radar, whose points carry no Doppler~(\cref{sec:datasets}), and both the spectral value and Doppler on RADIal.
On K-Radar this reverses the density trend entirely.
AP peaks at $N{=}10\%$ and then declines, with the gap to the full feature set widening from $5.5$ to $13.1$ AP at full density.
RADIal shows a milder form of the same effect, its peak shifting from $N{=}90\%$ to $N{=}40\%$.
The spectral features thus let the detector separate informative returns from the clutter that relaxed thresholds admit.

\paragraph{A global threshold replaces CFAR.}
Where a point budget calls for a sparser RD map, a global threshold thins it as well as CFAR does, since top-$N\%$ matches or leads OS-CFAR at most densities~(\cref{tab:rd_sweep}).
CFAR also needs reference and guard windows sized in bins of each radar's grid~(\cref{S-sec:supp_oscfar}), whereas a global threshold has nothing to tune per sensor.
The same holds for selecting angles, where top-$k$ leads OS-CFAR at every matched density on K-Radar and at all but one on RADIal~(\cref{tab:angle_sweep}), as OS-CFAR leaves many peaks without any angle.
Learning therefore does not need CFAR, since the RD map can be kept whole and a global threshold thins it where a budget requires.

\begin{table}[tb]
\small
\centering
\setlength{\tabcolsep}{12pt}
\begin{tabular}{@{}c@{\hspace{10pt}}cc@{\hspace{16pt}}cc@{}}
\toprule
& \multicolumn{2}{c}{K-Radar (AP)} & \multicolumn{2}{c}{RADIal (F1)} \\
\cmidrule(lr){2-3} \cmidrule(l){4-5}
$k$ & Top-$k$ & OS-CFAR & Top-$k$ & OS-CFAR \\
\midrule
1  & 65.7 & 63.9 & \textbf{94.6} & 85.7 \\
4  & 66.7 & \textbf{66.3} & 94.1 & 90.8 \\
8  & \textbf{67.1} & 65.0 & 94.0 & \textbf{92.2} \\
16 & 66.7 & 64.4 & 93.8 & 91.8 \\
32 & 66.8 & 64.3 & 84.3 & 89.4 \\
40 & 66.7 & 64.4 & 77.9 & 77.4 \\
48 & 66.4 & 64.0 & 71.2 & 65.6 \\
64 & 66.4 & 64.1 & 64.4 & 31.4 \\
72 & 66.2 & 63.9 & 61.7 & 16.1 \\
\bottomrule
\end{tabular}
\caption{\textbf{Angle sweep with the full RD map.}
Every RD cell is kept, so top-$k$ yields $16{,}384k$ points on K-Radar and $8{,}192k$ on RADIal. OS-CFAR thresholds are set to keep approximately $k$ angles per peak on average.
Performance is best with a handful of angles per peak, then declines slowly on K-Radar and collapses on RADIal beyond $k{=}16$.}
\label{tab:angle_sweep}
\end{table}

\paragraph{A handful of angles per peak is enough.}
With the full RD map retained, we turn to the next step of the chain and sweep the number of angles per peak with top-$k$ selection and with OS-CFAR on $A_p$~(\cref{tab:angle_sweep}).
On K-Radar, top-$k$ selection gains $1.4$ AP from $k{=}1$ to $k{=}8$, reaching $67.1$ AP and exceeding the best result of the RD sweep~(\cref{tab:rd_sweep}), and declines only slowly beyond it.
On RADIal, performance stays within one point up to $k{=}16$ and then collapses, losing $32.9$ F1 by $k{=}72$, consistent with the wider angular spread of its targets~(\cref{S-sec:supp_target_radial}).
A handful of angles per peak is therefore all that either dataset can use with conventional beamforming~(\cref{sec:target_analysis}), unlike the RD map, which can be kept in full without loss.

\begin{figure}[tb]
  \centering
  \begin{tikzpicture}
  \definecolor{cN}{HTML}{2A78D6}   %
  \definecolor{cE}{HTML}{EDA100}   %
  \begin{groupplot}[
      group style={group size=2 by 1, horizontal sep=0.9cm},
      scale only axis, width=2.88cm, height=2.6cm,
      tick label style={font=\scriptsize, black!80}, label style={font=\scriptsize},
      title style={font=\scriptsize\bfseries, yshift=-0.9ex},
      xlabel={points per frame}, scaled x ticks=false, xlabel style={yshift=0.6ex}, ylabel style={yshift=-0.4ex},
      axis line style={black!60}, tick style={black!60, line width=0.3pt},
      ymajorgrids, major grid style={black!10, line width=0.3pt},
      every axis plot/.append style={line width=0.8pt},
      legend style={font=\scriptsize, draw=none, fill=none, /tikz/every even column/.append style={column sep=0.8cm}},
      legend cell align=left,
    ]
    \nextgroupplot[title={K-Radar}, ylabel={AP}, ymin=61, ymax=66.5, ytick={62,64,66},
                   xmin=1000, xmax=17000, xtick={4000,8000,12000,16000}, xticklabels={4k,8k,12k,16k},
                   legend to name=enrlegend, legend columns=2]
      \addplot[cN, mark=*, mark size=1.15pt] coordinates
        {(1639,63.1) (2458,63.7) (4915,64.2) (8192,64.4) (9830,65.6) (12288,65.8) (14745,65.1) (16384,65.7)};
      \addlegendentry{Top-$N\%$}
      \addplot[cE, densely dashed, mark=triangle*, mark size=1.7pt, mark options={solid, draw=cE!55!black, line width=0.3pt}] coordinates
        {(1684,61.5) (3156,63.0) (5767,64.1) (8049,64.1) (11004,64.5) (12924,64.1) (14374,64.2) (16384,63.8)};
      \addlegendentry{Full enrichment~\cite{spectral_pcl_2026}}
    \nextgroupplot[title={RADIal}, ylabel={F1}, ymin=91, ymax=96, ytick={91,93,95},
                   xmin=0, xmax=8400, xtick={0,2000,4000,6000,8000}, xticklabels={0,2k,4k,6k,8k}]
      \addplot[cN, mark=*, mark size=1.15pt] coordinates
        {(820,91.9) (1229,92.8) (2458,93.9) (3277,94.6) (4096,94.5) (4915,94.6) (6144,94.3) (7372,95.0) (8192,94.6)};
      \addplot[cE, densely dashed, mark=triangle*, mark size=1.7pt, mark options={solid, draw=cE!55!black, line width=0.3pt}] coordinates
        {(819,91.3) (1229,92.6) (2474,93.5) (3310,94.0) (4121,95.3) (4940,94.9) (6152,95.1) (7373,94.8) (8192,95.0)};
  \end{groupplot}
  \node[anchor=north, inner sep=0pt] at ($(current bounding box.south) - (0,0.08)$)
    {\pgfplotslegendfromname{enrlegend}};
\end{tikzpicture}
  \caption{\textbf{Adding points against hand-crafted enrichment.}
     Full enrichment~\cite{spectral_pcl_2026} vs. the RD sweep in~\cref{tab:rd_sweep}, with top-$N\%$ selection for both curves.
     Full enrichment points are counted after neighborhood enrichment.
     Enrichment is on par with adding points on RADIal and below it at every density on K-Radar.}
  \label{fig:enrichment}
\end{figure}
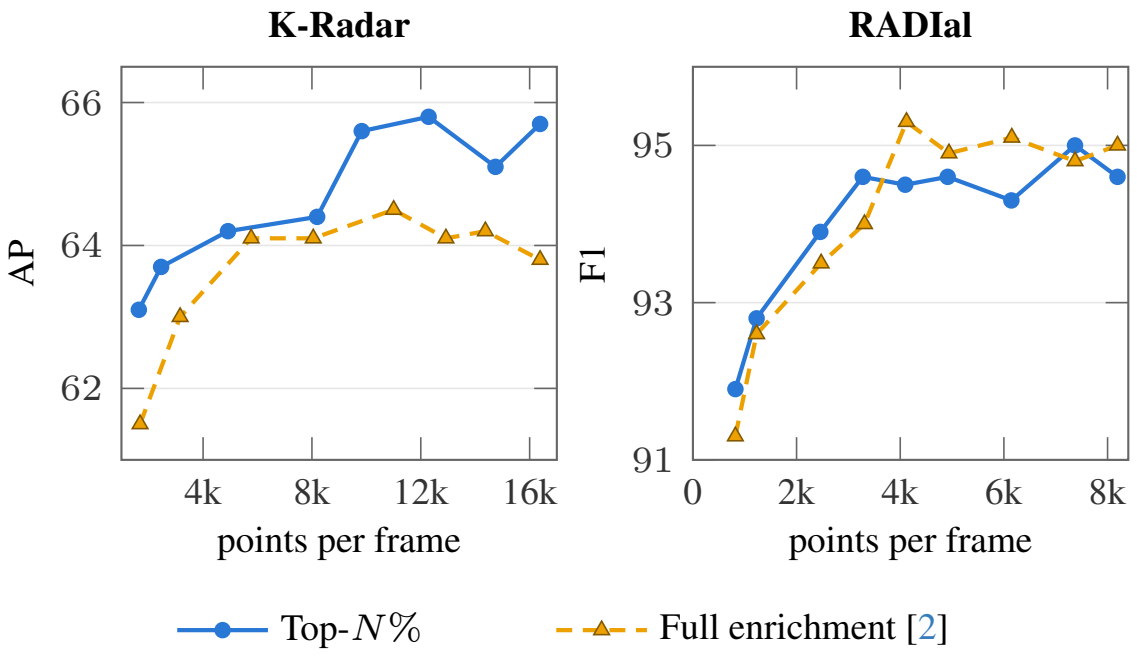

\paragraph{Extra points replace hand-crafted enrichment.}
We compare the full enrichment of~\cite{spectral_pcl_2026} against adding points~(\cref{tab:rd_sweep}), with top-$N\%$ selection in both cases and matching densities after neighborhood enrichment~(\cref{fig:enrichment}).
On RADIal, enrichment stays within $0.8$ F1 of plain points at every density.
On K-Radar, it falls below plain points at every density, peaking at $64.5$ against $65.8$ AP.
As with any enrichment rule, its window and sector sizes are set in bins of each sensor's grid, and the two angle grids differ widely.
Keeping the sector width of~\cite{spectral_pcl_2026} yields five sector features on K-Radar against $32$ on RADIal, whereas matching the sector count would change what each sector summarizes.
In both cases, the enriched points of the two radars differ in feature dimension or in meaning, which works against sharing one detector.
Adding points, in RD or in angle, only needs a looser threshold and keeps the same point format for every radar.
Extra points therefore recover spectral information more reliably than hand-crafted enrichment.

\begin{figure}[t]
\centering
\begin{subfigure}{0.48\columnwidth}
  \centering
  \includegraphics[width=\linewidth]{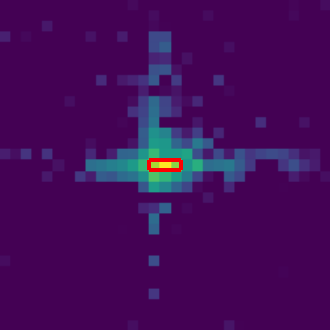}
  \caption{Range-Doppler}
  \label{fig:target_signature_rd}
\end{subfigure}
\hfill
\begin{subfigure}{0.48\columnwidth}
  \centering
  \raisebox{\depth}{\scalebox{1}[-1]{\includegraphics[width=\linewidth]{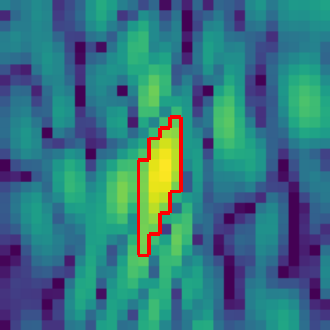}}}
  \caption{Azimuth-Elevation}
  \label{fig:target_signature_ae}
\end{subfigure}
\caption{\textbf{Target signature in RD and angle spectra.}
Crops of $31 \times 31$ cells around the peak of a sedan, with its signature, the connected cells within $10$ dB, outlined in red.
Targets are concentrated in a few RD cells and are smeared across tens of angle cells surrounded by strong sidelobes.}
\label{fig:target_signature}
\end{figure}

\subsection{Why RD peaks help more than angles}
\label{sec:target_analysis}

\paragraph{Targets concentrate in RD and smear in angle.}

To see why the RD threshold can be relaxed all the way while extra angles per peak stop helping after a handful, we measure how a target spreads in each domain.
We use the $9{,}538$ labeled targets of ten K-Radar sequences that cover all seven weather conditions, day and night, and five road types~(\cref{S-sec:supp_target_kradar}).
For each target, we take the strongest cell $(r_0, d_0, a_0, e_0)$ of $M$ within its box, widened by two bins, and extract the RD plane $M(:, :, a_0, e_0)$ and the angle spectrum $A_p = M(r_0, d_0, :, :)$ of its peak.
In each, the target's signature is the connected region of cells within $10$ dB of its peak.
A target signature covers a median of $3$ RD cells with $70\%$ of its power in the peak cell, against $43$ angle cells with $7\%$ of the power in the peak cell, and this contrast holds across all ten sequences.
In RD, a target is thus a compact peak whose strongest cell fixes its range and Doppler, whereas in angle it is smeared over a broad region of cells with similar power~(\cref{fig:target_signature}).
On RADIal the smear is wider, as a target covers $13$ RD cells against $274$ range-azimuth cells~(\cref{S-sec:supp_target_radial}).
This difference comes from resolution.
Range and Doppler resolution are set by the bandwidth and coherent processing interval, both of which can be made fine, whereas angular resolution is bounded by the array aperture.
The conventional beamforming behind both datasets' angle spectra adds strong sidelobes around the wide main lobe.

\paragraph{Extra RD cells add returns, extra angles widen them.}

Since a target occupies only a few RD cells, a peak admitted by a relaxed RD threshold is mostly a localized return that the strict threshold missed.
This could be a weak target, a weak part of an object, or clutter, and the spectral features let the detector tell these apart~(\cref{tab:rd_ablation}), so that the RD map can be kept in full without loss.
Extra angles per peak instead sample the same smeared signature.
With only $7\%$ of the power in the peak cell, the next strongest angle cells mostly lie in the main lobe that conventional beamforming spreads around the target.
On K-Radar, a few of them sharpen the target's signature, but more of them only spread the target over a larger and more ambiguous area.

\section{Limitations}

K-Radar and RADIal are, to our knowledge, the only public datasets with spectral data from a high-resolution imaging radar and labels suitable for benchmarking detection~(\cref{sec:related_work}).
As new ones appear, they can be added and evaluated in the same way.
Relaxed spectral point clouds are larger than conventional ones~(\cref{tab:sota_comparison}), particularly without an RD threshold, so a radar would have to output and transmit more data per frame.
Where bandwidth or storage is limited, the global threshold sets the point budget, and even one angle per RD cell keeps them ahead of every other method in AP$_{\mathrm{BEV}}$ at $0.26$\,MB on K-Radar~(\cref{sec:sota}).
Neither dataset allows replacing conventional beamforming with a sharper angle estimator, as K-Radar releases FFT-processed tensors and RADIal a calibration matrix without the antenna geometry.
A super-resolution estimator would concentrate targets into fewer angle cells and could make extra angles more useful.

\section{Conclusion}

We showed that the radar processing chain, relaxed for learning, is a better basis for unified radar perception than dense spectral tensors.
Our findings condense into a few simple principles.
The RD map needs no threshold, a handful of angles per RD cell is enough under conventional beamforming, and extra points replace hand-crafted enrichment.
Where a point budget calls for a sparser map, a global threshold replaces CFAR, so nothing is tuned per sensor.
With an off-the-shelf detector, the resulting relaxed spectral point clouds set a new state of the art on K-Radar and RADIal, ahead of methods built on dense tensors with $5$ to $29\times$ less storage.
As they take one form for every radar, we also trained, to our knowledge, the first detector on spectral data from two different radars, and it performs on par with per-dataset detectors.
Spectral point clouds let data from new radars join the same training set as datasets appear, and relaxing the chain makes the joint detector stronger by more than $3$ F1 on both radars, laying the groundwork for the pooled, cross-sensor training that a radar foundation model would require.

\section*{LLM Statement}

We used Claude Opus 5.5, Claude Opus 5, and Claude Fable 5.1 to help draft and edit the text, write the LaTeX figures and tables, and write parts of the experiment code.
The authors designed the study, verified all experiments, and take full responsibility for the content.

{
    \small
    \nocite{rtnh_plus_2025,adaradar2026,hyperradar2026}
    \bibliographystyle{ieeenat_fullname}
    \bibliography{main}
}

\maketitlesupplementary
\raggedbottom
\appendix
\makeatletter
\let\supp@label\label
\renewcommand{\label}[1]{\supp@label{#1}\supp@label{S-#1}}
\makeatother
\section{Training and evaluation}
\label{sec:supp_training}

\subsection{Training}
\label{sec:supp_train}
All runs use a single NVIDIA RTX PRO 6000 Blackwell GPU and train in full precision, except PointPillars, FFTRadNet and T-FFTRadNet on RADIal, which train with 16-bit mixed precision.
\Cref{tab:budgets} lists the training budgets.
Since K-Radar provides no validation split, every K-Radar model, including the baselines we re-run, is evaluated on the test set after every epoch, and we report the checkpoint with the highest test AP, except for joint training~(\cref{sec:supp_joint}).
On RADIal we report the checkpoint with the best validation score, F1 for detection and mIoU for segmentation.

\begin{table}[b]
\centering
\small
\setlength{\tabcolsep}{4pt}
\begin{tabular}{@{}lccc@{}}
\toprule
& K-Radar & \multicolumn{2}{c}{RADIal} \\
\cmidrule(l){3-4}
Model & Det. & Det. & Seg. \\
\midrule
RTNH & 20 & 30 & 30 \\
CenterPoint, VoxelNeXt & 20 & 30 & -- \\
PointPillars & 20 & 50 & -- \\
Dense baselines & 20 & 100 & 100 \\
Joint training and its baselines (RTNH) & 30 & 30 & -- \\
\bottomrule
\end{tabular}
\caption{\textbf{Training budgets in epochs.}
Det.\ and Seg.\ denote detection and free-space segmentation.
Dense baselines are CenterRadarNet and RADE-Net on K-Radar, and FFTRadNet and T-FFTRadNet on RADIal.}
\label{tab:budgets}
\end{table}

\subsection{Evaluation}
\label{sec:supp_eval}
K-Radar's labels and evaluation code have been revised since its release, and published results use different label versions and evaluation settings, so they cannot be compared directly.
We therefore re-run every K-Radar baseline under one protocol, with the version $2.1$ labels and the revised evaluation function provided by the dataset authors.
We keep only the objects that these labels mark as visible to the radar.
We evaluate over a region of interest of $x \in [0, 72]$, $y \in [-16, 16]$, and $z \in [-2, 7.6]$\,m, apply an azimuth filter of $\theta \in [-53^\circ, 53^\circ]$, and retain frames containing no objects.
This region is wider than that of prior work, $x \in [0, 72]$, $y \in [-6.4, 6.4]$, and $z \in [-2, 6]$\,m, and contains $12{,}598$ more sedan and bus or truck objects, $6{,}313$ of them in the test split.
The added objects make the comparison more complete and, together with the label revision, account for the gap between our re-run baselines and their published values.
We exclude $116$ corrupted frames spanning two test sequences, and otherwise use the official train and test splits.
We report AP at confidence and IoU thresholds of $0.3$, and at an IoU of $0.5$ in~\cref{sec:supp_iou}.

On RADIal we follow the official evaluation protocol, computing F1 from precision and recall averaged over nine confidence thresholds at an IoU of $0.5$, over a range of $5$ to $100$\,m, with the official train, validation and test splits of $6{,}231$, $986$ and $1{,}035$ frames.
We evaluate on the full test split, including the frames flagged as difficult~(\cref{sec:supp_excluded}).
Free-space segmentation is scored as in the official evaluation, by the IoU of each frame over $0$ to $50$\,m with predictions thresholded at $0.5$ after the sigmoid, averaged over frames.

\subsection{Detector configurations}
\label{sec:supp_detector_cfg}

\paragraph{RTNH on K-Radar.}
RTNH is a single-stage anchor-based 3D detector.
Points are converted to Cartesian coordinates and encoded by a per-point linear layer.
They are then scattered into a sparse voxel grid, where features of co-located points are max-pooled.
A sparse 3D convolutional encoder extracts multi-scale features, and each scale is collapsed to a bird's-eye-view (BEV) map and upsampled.
The maps are then concatenated and fed to an anchor-based head that predicts class scores and 3D boxes.
We adopt its architecture, anchors and loss unchanged and replace only its input pipeline with our point clouds.
In this pipeline, a scatter operation replaces the CUDA voxelization, whose kernel gives nondeterministic results across identical runs.
We start from the \texttt{cfg\_RTNH\_wide} configuration of K-Radar and retain its $0.4$\,m voxel grid, channel widths, anchor sizes, matching thresholds and loss weights.
We train with AdamW at a learning rate of $10^{-3}$, cosine-annealed to $10^{-4}$, with a batch size of $8$.

\paragraph{PointPillars on RADIal.}
Following~\cite{spectral_pcl_2026}, we use a lightweight PointPillars variant with reduced channel widths and increased depth, paired with the detection head of FFTRadNet~\cite{RADIal2022}.
Points are pillarized in polar coordinates on a range-azimuth grid matching the output detection map.
Doppler and spectral value are standardized using dataset statistics.
A per-pillar PointNet encodes the pillar features, which a convolutional BEV backbone and upsampling neck then process.
The detection head decodes the result into a binary detection map with range-azimuth regression and is trained with the losses of FFTRadNet.
The grid spans $0$ to $108$\,m in range and $\pm 1.62$\,rad in azimuth in $256 \times 448$ cells.
The neck concatenates its three scales into a $384$-channel map at $128 \times 224$.
Relative to the reference PointPillars implementation, the variant narrows the backbone from $[64, 128, 256]$ to $[64, 64, 128]$ channels.
It also runs five blocks in every stage rather than $[3, 5, 5]$.
We train with AdamW at a learning rate of $2.5 \times 10^{-4}$, betas of $(0.95, 0.99)$ and weight decay $0.01$, with a batch size of $8$.

\paragraph{Other detectors.}
CenterPoint~\cite{centerpoint_2021} uses the voxel-based configuration of OpenPCDet for Waymo, with the VoxelResBackBone8x encoder and $0.1 \times 0.1 \times 0.24$\,m voxels.
VoxelNeXt~\cite{voxelnext_2023} uses its sparse 3D backbone with $0.1 \times 0.1 \times 0.2$\,m voxels.
On K-Radar, the PointPillars variant replaces only the body of RTNH and keeps the rest of RTNH as proposed.
RTNH's anchor head then takes the $384$ channels of the PointPillars neck instead of $768$.
Points are pillarized on a Cartesian $360 \times 160$ grid of $0.2$\,m cells, which the backbone halves to RTNH's $180 \times 80$ anchor grid of $0.4$\,m.
Channel widths, depth, optimizer and learning rate follow the RADIal variant.
On RADIal, RTNH, CenterPoint and VoxelNeXt voxelize $x \in [0, 96]$ and $y \in [-24, 24]$\,m, which contains every detection and free-space label.
They resample their BEV map onto RADIal's $128 \times 224$ range-azimuth grid and use the detection head and loss of FFTRadNet.

\paragraph{Dense baselines.}
We train CenterRadarNet, RADE-Net, FFTRadNet and T-FFTRadNet as released.
Like every RADIal model, the latter two learn detection and free-space segmentation as separate models.

\paragraph{Segmentation head.}
Every segmentation model is trained for free space alone and uses the free-space head of the FFTRadNet reference code.
This head has two residual blocks of two $3 \times 3$ convolutions each, with $128$ and $64$ channels.
A final $1 \times 1$ convolution gives one logit per cell of the $256 \times 224$ label grid, and the head is trained with the labels and loss of FFTRadNet.
RTNH samples its Cartesian BEV map bilinearly at the true position of each label cell.
FFTRadNet and T-FFTRadNet upsample their range-azimuth decoder maps to the label grid cell for cell.

\subsection{Joint training}
\label{sec:supp_joint}
The joint model and its per-dataset baselines use RTNH as configured for RADIal~(\cref{sec:supp_detector_cfg}) on both datasets.
Each joint batch holds four frames from each dataset.
Every run draws $17{,}458$ frames per epoch from each dataset it trains on, matching the size of K-Radar's training split.
Each epoch therefore covers K-Radar's full training split and cycles through RADIal's about $2.8$ times.
Sedans and buses or trucks are merged into one vehicle class.
Each K-Radar vehicle becomes a single BEV point at the midpoint of its front or rear face, whichever is nearer to the radar.
This point is then mapped by a registration fitted to RADIal's labeling convention.
On K-Radar, F1 is computed as on RADIal, against the labels in our region of interest.
As in all our K-Radar experiments, only vehicles visible to the radar are labeled.
In training, vehicles not visible to the radar are excluded from the loss instead of being treated as background.
Doppler, in m/s, and the logarithmic spectral value are standardized per dataset.
K-Radar's Doppler axis is shifted so that its zero bin corresponds to zero radial velocity.
The elevation bias of each radar is removed, and heights are measured from the road so that both radars share one height reference.
The joint model keeps the checkpoint with the highest unweighted mean of its F1 on RADIal's validation split and K-Radar's test split.
Each per-dataset baseline keeps the checkpoint with the highest F1 on its own dataset.

\section{Point cloud generation}
\label{sec:supp_generation}

\subsection{OS-CFAR settings}
\label{sec:supp_oscfar}
Each sweep keeps the reference window and guard fixed and varies only $\tau$.
In range by Doppler bins, the RD windows are $27 \times 15$ on K-Radar's $256 \times 64$ map and $25 \times 11$ on RADIal's $512 \times 16$ folded map~(\cref{sec:supp_ddma}), with guards of $11 \times 7$ and $13 \times 7$.
In azimuth by elevation bins, the angle windows are $19 \times 11$ and $65 \times 11$, with guards of $7 \times 5$ and $33 \times 11$.
Thresholds are specified in dB and applied as $10^{\tau/10}$ in the SNR test.
\Cref{tab:oscfar_thresholds} gives the value used at each operating point.

\begin{table*}[t]
\centering
\setlength{\tabcolsep}{4pt}
\small
\begin{tabular}{@{}rrr@{\hspace{10pt}}rrr@{\hspace{16pt}}rrr@{\hspace{10pt}}rrr@{}}
\toprule
\multicolumn{6}{c}{RD sweep} & \multicolumn{6}{c}{Angle sweep} \\
\cmidrule(r){1-6} \cmidrule(l){7-12}
\multicolumn{3}{c}{K-Radar} & \multicolumn{3}{c}{RADIal} & \multicolumn{3}{c}{K-Radar} & \multicolumn{3}{c}{RADIal} \\
\cmidrule(r){1-3} \cmidrule(lr){4-6} \cmidrule(r){7-9} \cmidrule(l){10-12}
$\tau$ (dB) & Points & $N$\% & $\tau$ (dB) & Points & $N$\% & $\tau$ (dB) & Points & $k$ & $\tau$ (dB) & Points & $k$ \\
\midrule
0.99 & 1,600 & 9.8 & 2.00 & 811 & 9.9 & 12.623 & 16,890 & 1.0 & 16.727 & 8,051 & 1.0 \\
0.74 & 2,204 & 13.4 & 1.00 & 1,241 & 15.1 & 10.690 & 66,879 & 4.1 & 14.477 & 32,151 & 3.9 \\
0.24 & 4,903 & 29.9 & 0.05 & 2,538 & 31.0 & 9.940 & 133,119 & 8.1 & 13.040 & 64,472 & 7.9 \\
0.04 & 6,541 & 39.9 & $-0.22$ & 3,267 & 39.9 & 9.207 & 265,123 & 16.2 & 11.493 & 129,547 & 15.8 \\
$-0.15$ & 8,207 & 50.1 & $-0.50$ & 4,050 & 49.4 & 8.443 & 528,144 & 32.2 & 10.039 & 260,235 & 31.8 \\
$-0.35$ & 9,872 & 60.3 & $-0.91$ & 4,966 & 60.6 & 8.183 & 659,812 & 40.3 & 9.606 & 325,489 & 39.7 \\
$-0.75$ & 12,342 & 75.3 & $-2.00$ & 6,147 & 75.0 & 7.964 & 791,456 & 48.3 & 9.261 & 391,009 & 47.7 \\
$-2.50$ & 14,714 & 89.8 & $-5.15$ & 7,439 & 90.8 & 7.605 & 1,054,117 & 64.3 & 8.731 & 522,093 & 63.7 \\
 & &  &  & &  & 7.453 & 1,184,808 & 72.3 & 8.518 & 587,525 & 71.7 \\
\bottomrule
\end{tabular}
\caption{\textbf{OS-CFAR thresholds at every operating point.}
The RD sweep keeps the strongest angle per peak, and the angle sweep keeps the full RD map.
Points are means per frame, $N$\% is the share of RD cells kept, and $k$ is the mean number of angles kept per peak.
Each row gives the OS-CFAR entry at the matching density in the RD and angle sweeps.}
\label{tab:oscfar_thresholds}
\end{table*}

\subsection{DDMA Doppler folding on RADIal}
\label{sec:supp_ddma}
RADIal's transmitters each apply their own phase increment along slow time, so each of the $N_{\mathrm{tx}}$ transmit signals occupies its own Doppler sub-band.
A single target therefore appears as $N_{\mathrm{tx}}$ replicas, offset by multiples of $L$ bins, in the RD map of every receiver.
Let $S(r, d) = \sum_{i} |R_{\mathrm{rx}}(i, r, d)|$ denote the integrated amplitude of the $N_{\mathrm{rx}}$ per-receiver RD maps $R_{\mathrm{rx}}$.
Writing a Doppler bin as $d = \ell + qL$ with $\ell \in \{0, \dots, L-1\}$ and $q \in \{0, \dots, N_s - 1\}$ over $N_s = N_d / L$ sub-bands, we collapse the replicas by summing over $q$,
\begin{equation}
    \tilde{S}(r, \ell) = \sum_{q=0}^{N_s-1} S(r, \ell + qL),
    \label{eq:doppler_fold}
\end{equation}
and RD selection operates on the folded power map $\tilde{P} = \tilde{S}^2$.
On RADIal, $N_{\mathrm{tx}} = 12$, $N_{\mathrm{rx}} = 16$, $N_d = 256$ and $L = 16$, so $N_s = 16$.

Each retained peak $p$ therefore carries a range bin $r_p$ and a folded Doppler bin $\ell_p$.
The true Doppler must be recovered from these before the virtual array can be assembled.
Only $N_{\mathrm{tx}}$ of the $N_s$ sub-bands carry a transmit signal, and the remaining $N_\phi = N_s - N_{\mathrm{tx}} = 4$ form a silent span.
The first transmitter, TX$_0$, occupies the sub-band immediately preceding this span.
The replicas carry comparable energy, so the silent span is the only unambiguous landmark on the Doppler axis.
\Cref{alg:ddma} locates it by sliding an $N_\phi$-wide mean over the sub-band amplitudes at $r_p$ and taking its minimum.
This returns the Doppler bin $d^{(0)}_p$ of TX$_0$ on the full axis.
The remaining transmitters follow at fixed offsets, giving the ordered Doppler indices
\begin{equation}
\begin{split}
    \mathbf{t}_p &= \big(d^{(0)}_p + qL\big) \bmod N_d, \\
    q &\in \{0\} \cup \{N_\phi + 1, \dots, N_\phi + N_{\mathrm{tx}} - 1\}.
\end{split}
\label{eq:ddma_recovery}
\end{equation}
Gathering $R_{\mathrm{rx}}$ at $(r_p, \mathbf{t}_p)$ across all receivers yields the snapshot $v_p$ of $N_\mathrm{v} = N_{\mathrm{tx}} N_{\mathrm{rx}}$ virtual channels used for beamforming.
The bin $d^{(0)}_p$ also gives the Doppler carried by every point of peak $p$.

\begin{algorithm}[t]
\caption{TX$_0$ Doppler recovery}
\label{alg:ddma}
\begin{algorithmic}[1]
\Require $r_p$, $\ell_p$, amplitude row $S(r_p, \cdot)$
\State \textbf{Build sub-band indices}
\State $d_q \gets (\ell_p + qL) \bmod N_d$ \Comment{$q = 0, \dots, N_s-1$}
\State \textbf{Wrap for circular windowing}
\State $\tilde{d} \gets \big[d_0, \dots, d_{N_s-1}, d_0, \dots, d_{N_\phi-1}\big]$
\State \textbf{Sample along the wrapped sub-bands}
\State $x_q \gets S(r_p, \tilde{d}_q)$ \Comment{$q = 0, \dots, N_s+N_\phi-1$}
\State \textbf{Cumulative sum}
\State $C_q \gets \sum_{u=0}^{q} x_u$
\State \textbf{Sliding mean of $x_{q+1}$ to $x_{q+N_\phi}$}
\State $\bar{x}_q \gets \dfrac{C_{q+N_\phi} - C_q}{N_\phi}$
\State \textbf{Locate the silent span}
\State $g \gets \arg\min_q \bar{x}_q$ \Comment{$q = 0, \dots, N_s-1$}
\State \textbf{TX$_0$ bin on the full axis}
\State \Return $d^{(0)}_p = \ell_p + gL$ \Comment{$\in \{0, \dots, N_d-1\}$}
\end{algorithmic}
\end{algorithm}

\section{Methods not included in the comparison}
\label{sec:supp_excluded}

Our comparison includes only results obtained under our evaluation protocol~(\cref{sec:supp_eval}), either re-run by us or, on RADIal, reported on the full test split as in~\cite{sparseradnet2024}.
The reported results below fall short of these conditions, so we leave them out.

\paragraph{K-Radar.}
RTNH+~\cite{rtnh_plus_2025} revises both the input pipeline and the architecture of RTNH, filtering the spatial cube with a two-stage CFAR and adding a vertical encoding module.
Its reported results use a region of $0$ to $72$\,m in range and $\pm 6.4$\,m laterally, against $\pm 16$\,m in ours, so they cannot be compared directly.
Re-running it on our region of interest is not possible either, since its release omits the preprocessing needed to retrain it.

\paragraph{RADIal.}
TransRadar~\cite{transradar2024} and HyperRadar~\cite{hyperradar2026} report RADIal results corresponding to $97.8$ and $98.7$ F1 from dense tensors.
These are far above SparseRadNet~\cite{sparseradnet2024} at $93.8$ F1, the best other method on dense tensors evaluated on the full test split.
Neither releases code or trained models for RADIal, nor states which test frames it evaluates.
Their results can therefore neither be reproduced exactly nor checked against the official protocol.
This matters because the original RADIal paper evaluates on all test frames, including those flagged as difficult~\cite{RADIal2022}.
Its released evaluation code drops these frames unless its \texttt{difficult} option is set.
Recall on these frames is far lower~\cite{sparseradnet2024}, so dropping them inflates results.
AdaRadar~\cite{adaradar2026}, whose released code keeps this default, reports $96.6$ F1 for FFTRadNet, against $88.9$ in the original paper.
For TransRadar, the authors of SparseRadNet~\cite{sparseradnet2024} reimplemented and evaluated it on the full test split.
There it reaches $92.9$ F1, far below the reported $97.8$.
Since this result follows our protocol, we use it in our comparison.
No such reimplementation has been published for HyperRadar, so we leave it out.

\section{Detector independence}
\label{sec:supp_detectors}

\Cref{tab:supp_detectors} compares conventional and relaxed point clouds with three further off-the-shelf detectors, the pillar-based PointPillars~\cite{pointpillars_2019} in the variant of~\cite{spectral_pcl_2026}, and the voxel-based CenterPoint~\cite{centerpoint_2021} and VoxelNeXt~\cite{voxelnext_2023}~(\cref{sec:supp_detector_cfg}).

\begin{table}[t]
\centering
\small
\setlength{\tabcolsep}{2.2pt}
\begin{tabular}{@{}lcccc@{\hspace{5pt}}ccc@{}}
\toprule
& \multicolumn{4}{c}{K-Radar} & \multicolumn{3}{c}{RADIal} \\
\cmidrule(lr){2-5} \cmidrule(l){6-8}
& \multicolumn{2}{c}{Sedan} & \multicolumn{2}{c}{Bus or Truck} & & & \\
\cmidrule(lr){2-3} \cmidrule(lr){4-5}
Detector & AP$_{\mathrm{BEV}}$ & AP$_{\mathrm{3D}}$ & AP$_{\mathrm{BEV}}$ & AP$_{\mathrm{3D}}$ & AP & AR & F1 \\
\midrule
\multicolumn{8}{@{}l}{\textit{Conventional point clouds}} \\
PointPillars~\cite{pointpillars_2019} & 63.7 & 55.7 & 45.6 & 35.2 & 91.2 & 94.1 & 92.6 \\
CenterPoint~\cite{centerpoint_2021} & 64.9 & 56.7 & 36.0 & 31.5 & 95.4 & 93.3 & 94.3 \\
VoxelNeXt~\cite{voxelnext_2023} & 63.2 & 56.4 & 36.9 & 31.9 & 96.5 & 92.8 & 94.6 \\
RTNH~\cite{kradar2022} & 62.9 & 55.1 & \underline{46.3} & \underline{38.0} & 94.9 & 95.8 & 95.3 \\
\midrule
\multicolumn{8}{@{}l}{\textit{Relaxed spectral point clouds (ours)}} \\
PointPillars & 64.1 & 58.1 & 44.0 & 31.9 & 95.0 & 93.1 & 94.0 \\
CenterPoint & \underline{66.7} & \textbf{60.5} & 34.0 & 29.2 & \textbf{97.4} & 93.5 & 95.4 \\
VoxelNeXt & 65.3 & 57.5 & 42.6 & 37.1 & \underline{96.9} & \underline{96.4} & \underline{96.6} \\
RTNH & \textbf{67.1} & \underline{59.5} & \textbf{51.9} & \textbf{41.1} & \underline{96.9} & \textbf{97.2} & \textbf{97.1} \\
\bottomrule
\end{tabular}
\caption{\textbf{Detector independence.}
Relaxing the chain improves Sedan AP and RADIal F1 for every detector.
Conventional point clouds use OS-CFAR at about $10\%$ of the RD map with one angle per peak, and relaxed point clouds keep the full RD map with $k{=}8$ angles per peak.
Bold and underline mark the best and second-best results.}
\label{tab:supp_detectors}
\end{table}

Relaxing the chain improves Sedan AP$_{\mathrm{BEV}}$ and AP$_{\mathrm{3D}}$ and RADIal F1 for every detector, by $0.4$ to $4.2$ AP$_{\mathrm{BEV}}$ and $1.1$ to $2.0$ F1.
On relaxed point clouds, every detector outperforms all methods built on dense tensors in Sedan AP$_{\mathrm{BEV}}$ and F1, with at least $64.1$ AP against $60.0$ for RADE-Net and at least $94.0$ F1 against $93.8$ for SparseRadNet.

\section{Results at a stricter IoU threshold}
\label{sec:supp_iou}

\begin{table}[t]
\centering
\small
\setlength{\tabcolsep}{4pt}
\begin{tabular}{@{}lcccc@{}}
\toprule
& \multicolumn{2}{c}{Sedan} & \multicolumn{2}{c}{Bus or Truck} \\
\cmidrule(lr){2-3} \cmidrule(l){4-5}
Method & AP$_{\mathrm{BEV}}$ & AP$_{\mathrm{3D}}$ & AP$_{\mathrm{BEV}}$ & AP$_{\mathrm{3D}}$ \\
\midrule
Cube-extracted~\cite{enhanced_kradar_2023} + RTNH & 48.9 & 27.5 & 31.1 & 18.3 \\
CenterRadarNet~\cite{centerradarnet_2024} & 49.0 & 29.4 & 29.8 & 15.3 \\
RADE-Net~\cite{rade_net_2026} & \underline{50.2} & \underline{30.8} & \underline{33.2} & \underline{18.4} \\
\midrule
Conventional + RTNH & 48.0 & 26.9 & 28.0 & 16.6 \\
Relaxed (ours) + RTNH & \textbf{54.0} & \textbf{31.2} & \textbf{36.0} & \textbf{24.1} \\
\bottomrule
\end{tabular}
\caption{\textbf{K-Radar results at IoU 0.5.}
Every model keeps its checkpoint selected at an IoU of $0.3$, and the median run is chosen by Sedan AP$_{\mathrm{BEV}}$ at $0.5$.
Bold and underline mark the best and second-best results.}
\label{tab:supp_iou}
\end{table}

\Cref{tab:supp_iou} repeats the K-Radar state-of-the-art comparison at an IoU threshold of $0.5$.
Relaxed spectral point clouds remain best on all four metrics, and their gain over the conventional point cloud grows from $4.2$ to $6.0$ Sedan AP$_{\mathrm{BEV}}$.
In Sedan AP, the conventional point cloud now falls below both dense methods, while the relaxed one stays ahead.

\section{Additional sweeps}
\label{sec:supp_sweeps}

\subsection{Cube-extracted point cloud density}
\label{sec:supp_cube}
The original K-Radar pipeline averages out the Doppler dimension to obtain a spatial cube and interpolates it onto a Cartesian grid.
Its follow-up work~\cite{enhanced_kradar_2023} additionally keeps the top-$N\%$ cells by power and feeds them to RTNH.
Sweeping $N$, performance peaks at $1\%$ of the cube and saturates beyond it~(\cref{tab:top_N_cartesian_cube}), with a $24$-fold increase in points yielding no gain.
The $1\%$ setting is the cube-extracted point cloud of the state-of-the-art comparison.

\begin{table}[tb]
\centering
\small
\begin{tabular}{@{}rrc@{}}
\toprule
$N$\% & Points & AP \\
\midrule
0.1 & 15,000    & 54.8 \\
0.5 & 75,000    & 59.8 \\
1   & 150,000   & \textbf{61.4} \\
4   & 600,000   & 61.0 \\
8   & 1,200,000 & 61.2 \\
12  & 1,800,000 & 60.5 \\
16  & 2,400,000 & 60.8 \\
20  & 3,000,000 & 60.7 \\
24  & 3,600,000 & 60.8 \\
\bottomrule
\end{tabular}
\caption{\textbf{Cube-extracted point cloud density on K-Radar.}
Keeping more of the Cartesian cube saturates performance beyond $1\%$ of its cells.}
\label{tab:top_N_cartesian_cube}
\end{table}

\subsection{Angle-first selection}
\label{sec:supp_angle_first}
To isolate the contribution of the angle spectrum, we reverse the order of selection~(\cref{tab:ae_first_sweep}).
We keep the top-$N\%$ of the angle spectrum, aggregated over range and Doppler, and the strongest RD cell for each retained direction.
For K-Radar we sum the tensor over range and Doppler, and for RADIal we beamform every RD cell before summing.
This configuration is diagnostic rather than a processing chain we propose.
Performance again increases with density, but the best angle-first setting falls far short of the sparsest top-$N\%$ setting of the RD sweep.
The gap is $21.0$ AP on K-Radar and $14.2$ F1 on RADIal, both at $N{=}90\%$ against $N{=}10\%$.
It holds at matched budgets, where $8{,}261$ angle-first points reach $77.4$ F1 on RADIal against $94.6$ F1 for the full RD map of $8{,}192$ cells with one angle each.

The complementary configuration keeps the full angle spectrum and sweeps the number $k$ of RD cells kept per direction~(\cref{tab:rd_sweep_full_ae}), so that $k{=}1$ is the $N{=}100\%$ setting of the angle-first sweep.
Performance improves from $41.8$ to $60.8$ AP on K-Radar and from $77.4$ to a peak of $90.5$ F1 on RADIal.
It saturates from $k{=}32$ onward, varying by at most $0.5$ AP and $1.1$ F1 as the point count more than doubles.
The K-Radar plateau of $60.3$ to $60.8$ AP lies close to the $61.4$ AP of the cube-extracted point cloud~(\cref{tab:top_N_cartesian_cube}), which likewise keeps cells without selecting RD peaks first.
The best K-Radar result still requires $285{,}048$ points, more than $20\times$ the $12{,}288$ at which RD-first selection reaches $65.8$ AP.
Adding RD cells to an unrestricted angle spectrum therefore cannot recover what selecting RD peaks first provides.

\begin{table}[tb]
\centering
\small
\begin{tabular}{@{}rrc@{\hspace{16pt}}rc@{}}
\toprule
& \multicolumn{2}{c}{K-Radar} & \multicolumn{2}{c}{RADIal} \\
\cmidrule(lr){2-3} \cmidrule(l){4-5}
$N$\% & Points & AP & Points & F1 \\
\midrule
10  & 396   & 29.7 & 826   & 34.0 \\
15  & 594   & 32.2 & 1,239 & 42.4 \\
30  & 1,188 & 36.6 & 2,478 & 60.4 \\
40  & 1,584 & 38.2 & 3,304 & 63.3 \\
50  & 1,979 & 39.7 & 4,130 & 67.5 \\
60  & 2,375 & 40.8 & 4,956 & 71.0 \\
75  & 2,969 & 41.5 & 6,195 & 74.7 \\
90  & 3,563 & \textbf{42.1} & 7,434 & \textbf{77.7} \\
100 & 3,959 & 41.8 & 8,261 & 77.4 \\
\bottomrule
\end{tabular}
\caption{\textbf{Angle-first sweep with the strongest RD cell per direction.}
Even the best setting falls far short of the sparsest RD-first point cloud.}
\label{tab:ae_first_sweep}
\end{table}

\begin{table}[tb]
\centering
\small
\begin{tabular}{@{}rrc@{\hspace{16pt}}rc@{}}
\toprule
& \multicolumn{2}{c}{K-Radar} & \multicolumn{2}{c}{RADIal} \\
\cmidrule(lr){2-3} \cmidrule(l){4-5}
$k$ & Points & AP & Points & F1 \\
\midrule
1  & 3,959   & 41.8 & 8,261   & 77.4 \\
4  & 15,836  & 52.3 & 33,044  & 83.3 \\
8  & 31,672  & 56.3 & 66,088  & 85.9 \\
16 & 63,344  & 59.4 & 132,176 & 88.2 \\
32 & 126,688 & 60.4 & 264,352 & 90.1 \\
40 & 158,360 & 60.3 & 330,440 & \textbf{90.5} \\
48 & 190,032 & 60.3 & 396,528 & 89.4 \\
64 & 253,376 & 60.5 & 528,704 & 90.0 \\
72 & 285,048 & \textbf{60.8} & 594,792 & 89.9 \\
\bottomrule
\end{tabular}
\caption{\textbf{RD sweep on the full angle spectrum.}
Every direction is kept with its $k$ strongest RD cells.
Performance saturates far below that of RD-first selection.}
\label{tab:rd_sweep_full_ae}
\end{table}

\subsection{Full-enrichment density}
\label{sec:supp_enrichment}
\Cref{tab:enrichment_kradar,tab:enrichment_radial} give the density sweeps behind the comparison of full enrichment~\cite{spectral_pcl_2026} with adding points.
On RADIal we use the setting of~\cite{spectral_pcl_2026}, a $3 \times 3$ RD window and $32$ azimuth sectors of about $23$ bins each.
On K-Radar we adapt it to the grid, with a $5 \times 3$ RD window and five sectors of about $21$ bins each.
Densities are reported after the RD window is applied, since it inflates the point count by up to $4.6\times$ at the sparsest setting.
Performance is nearly flat above about $20\%$ density on K-Radar, and F1 on RADIal climbs to about $50\%$ density and plateaus beyond it.

\begin{table}[tb]
\centering
\setlength{\tabcolsep}{3pt}
\small
\begin{tabular}{@{}rr@{\hspace{10pt}}cc@{\hspace{10pt}}cc@{}}
\toprule
& & \multicolumn{2}{c}{Sedan} & \multicolumn{2}{c}{Bus or Truck} \\
\cmidrule(lr){3-4} \cmidrule(l){5-6}
$N$\% & Points & AP$_{\mathrm{BEV}}$ & AP$_{\mathrm{3D}}$ & AP$_{\mathrm{BEV}}$ & AP$_{\mathrm{3D}}$ \\
\midrule
4.6  & 753    & 57.0 & 51.0 & 38.9 & 30.6 \\
10.3 & 1,684  & 61.5 & 55.3 & 44.4 & 36.1 \\
19.3 & 3,156  & 63.0 & 54.9 & \textbf{46.6} & 34.0 \\
35.2 & 5,767  & 64.1 & 56.1 & 45.4 & 34.0 \\
49.1 & 8,049  & 64.1 & 57.9 & 46.2 & 35.8 \\
67.2 & 11,004 & \textbf{64.5} & \textbf{58.4} & 46.3 & 36.0 \\
78.9 & 12,924 & 64.1 & 56.5 & 45.7 & \textbf{38.3} \\
87.7 & 14,374 & 64.2 & 58.3 & 44.2 & 31.5 \\
100.0 & 16,384 & 63.8 & 57.5 & 45.1 & 34.3 \\
\bottomrule
\end{tabular}
\caption{\textbf{Full-enrichment density sweep on K-Radar.}
Densities are measured after the RD window is applied.}
\label{tab:enrichment_kradar}
\end{table}

\begin{table}[tb]
\centering
\small
\begin{tabular}{@{}rrccc@{}}
\toprule
$N$\% & Points & AP & AR & F1 \\
\midrule
10.0  &   819 & 91.9 & 90.6 & 91.3 \\
15.0  & 1,229 & 93.1 & 92.1 & 92.6 \\
30.2  & 2,474 & 93.0 & 94.0 & 93.5 \\
40.4  & 3,310 & 93.2 & 94.8 & 94.0 \\
50.3  & 4,121 & 95.5 & \textbf{95.1} & \textbf{95.3} \\
60.3  & 4,940 & 95.7 & 94.0 & 94.9 \\
75.1  & 6,152 & \textbf{96.5} & 93.8 & 95.1 \\
90.0  & 7,373 & 95.1 & 94.6 & 94.8 \\
100.0 & 8,192 & 95.2 & 94.8 & 95.0 \\
\bottomrule
\end{tabular}
\caption{\textbf{Full-enrichment density sweep on RADIal.}
Thresholds are chosen so that the density after the RD window lands on the density grid of the RD sweep.}
\label{tab:enrichment_radial}
\end{table}

\begin{table*}[t]
\centering
\small
\begin{tabular}{@{}rlll@{\hspace{14pt}}r@{\hspace{14pt}}rr@{\hspace{14pt}}rr@{}}
\toprule
& & & & & \multicolumn{2}{c}{Extent (cells)} & \multicolumn{2}{c}{Peak share (\%)} \\
\cmidrule(lr){6-7} \cmidrule(l){8-9}
Seq. & Road type & Time & Weather & Targets & RD & Angle & RD & Angle \\
\midrule
1  & urban       & night & normal     & 1,051 & 3 & 39 & 61.0 & 7.1 \\
9  & highway     & day   & normal     & 2,327 & 3 & 39 & 69.7 & 7.2 \\
13 & highway     & day   & overcast   & 393   & 3 & 41 & 70.0 & 6.9 \\
23 & urban       & night & rain       & 1,536 & 3 & 44 & 70.3 & 6.7 \\
26 & countryside & day   & rain       & 653   & 2 & 47 & 73.3 & 6.3 \\
30 & parking lot & day   & sleet      & 809   & 2 & 47 & 73.7 & 5.9 \\
36 & parking lot & night & sleet      & 393   & 3 & 51 & 70.1 & 5.4 \\
39 & mountain    & day   & fog        & 596   & 3 & 38 & 66.8 & 7.4 \\
48 & highway     & night & light snow & 885   & 2 & 41 & 73.2 & 6.9 \\
58 & urban       & day   & heavy snow & 895   & 2 & 75 & 76.2 & 4.3 \\
\midrule
\multicolumn{4}{@{}l}{All} & 9,538 & 3 & 43 & 70.2 & 6.7 \\
\bottomrule
\end{tabular}
\caption{\textbf{Scene conditions and median target footprint of the K-Radar sequences.}
In every condition, a target occupies a few RD cells but tens of angle cells.}
\label{tab:target_sequences}
\end{table*}

\section{Target analysis}
\label{sec:supp_target}

\subsection{K-Radar sequences}
\label{sec:supp_target_kradar}
The target analysis uses ten K-Radar sequences, selected to span all seven weather conditions, both day and night, and five road types.
\Cref{tab:target_sequences} lists their conditions together with the median footprint of their targets, where the extent counts the cells of a target's signature and the peak share is the fraction of its power in the peak cell.
In every sequence a target covers two or three RD cells with $61$ to $76\%$ of its power in the peak, against $38$ to $75$ angle cells with $4$ to $7\%$.

\paragraph{Target signatures.}
\Cref{fig:signature_gallery} shows one target for each weather condition, taken from the sequences of~\cref{tab:target_sequences}.
Both planes are cropped to $31 \times 31$ cells around the peak and drawn at the same scale, so one cell covers the same area in each.
In every scene, the RD signature stays within a few cells, while the angle signature covers tens.
In the camera image, the RD cells fall on a single spot, since they share the peak's direction, whereas the angle cells cover a broad patch around it.
For the distant target in fog, this patch extends well beyond the vehicle.

\newlength{\galh}\setlength{\galh}{2.7cm}
\newlength{\galcw}\setlength{\galcw}{2.6087\galh}
\newlength{\gallw}\setlength{\gallw}{3.3cm}
\newcommand{\galrow}[7]{%
  \parbox[c]{\gallw}{\raggedleft\footnotesize\textbf{#2}\\ #3\\[2pt] #4 at $#5$\,m\\ RD: $#6$ cells\\ Angle: $#7$ cells}\hspace{4pt}%
  \raisebox{-0.5\height}{\includegraphics[height=\galh]{figures/#1_camera.png}}\hspace{4pt}%
  \raisebox{-0.5\height}{\includegraphics[height=\galh]{figures/#1_RD_plane.pdf}}\hspace{4pt}%
  \raisebox{-0.5\height}{\includegraphics[height=\galh]{figures/#1_AE_plane.pdf}}}

\begin{figure*}[p]
\centering
\parbox[b]{\gallw}{\mbox{}}\hspace{4pt}%
\parbox[b]{\galcw}{\centering\small Camera}\hspace{4pt}%
\parbox[b]{\galh}{\centering\small Range-Doppler}\hspace{4pt}%
\parbox[b]{\galh}{\centering\small Azimuth-elevation}
\\[3pt]
\galrow{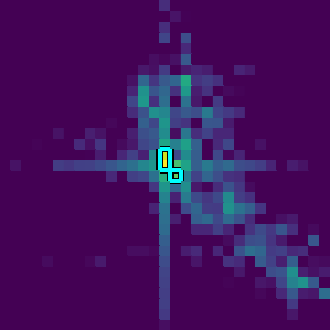}{Normal}{Urban, night}{Bus or truck}{15.6}{3}{36}\\[4pt]
\galrow{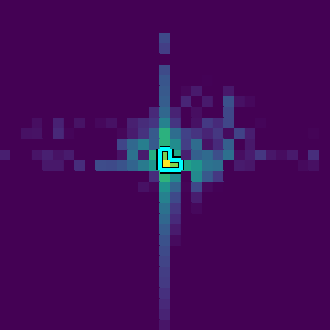}{Overcast}{Highway, day}{Sedan}{9.7}{3}{37}\\[4pt]
\galrow{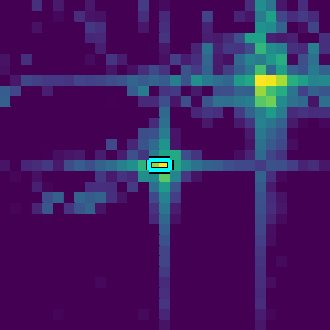}{Rain}{Countryside, day}{Sedan}{9.0}{2}{58}\\[4pt]
\galrow{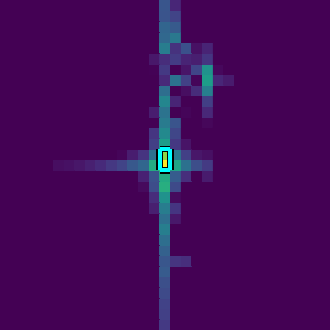}{Sleet}{Parking lot, night}{Bus or truck}{12.3}{2}{49}\\[4pt]
\galrow{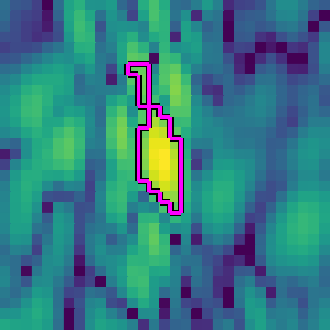}{Fog}{Mountain, day}{Sedan}{39.5}{5}{33}\\[4pt]
\galrow{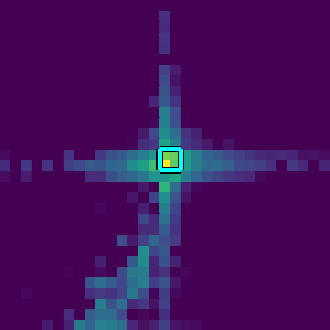}{Light snow}{Highway, night}{Bus or truck}{18.7}{4}{41}\\[4pt]
\galrow{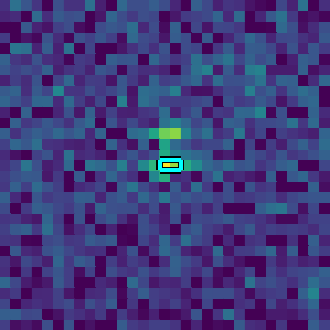}{Heavy snow}{Urban, day}{Bus or truck}{22.9}{2}{75}
\caption{\textbf{A target occupies a few RD cells but spreads across tens of angle cells in every weather condition.}
Both planes share one color scale, spanning $40$\,dB below the target's peak.
In the RD plane, range increases upward and Doppler to the right, and the AE plane is oriented as the camera view.
Outlines mark the signature.
In the camera image, cyan and magenta diamonds mark its RD and angle cells, and green boxes are ground-truth objects, with the target's drawn thicker.}
\label{fig:signature_gallery}
\end{figure*}

\subsection{RADIal}
\label{sec:supp_target_radial}
We repeat the analysis on all $9{,}596$ annotated targets of RADIal within the $5$ to $100$\,m range gate, over $7{,}187$ frames.
RADIal releases per-receiver RD maps, so we beamform each frame with the dataset's calibration matrix, giving a RAED tensor of $512$ range, $751$ azimuth, $11$ elevation and $16$ Doppler bins, with Doppler on the folded axis of~\cref{sec:supp_ddma}.
RADIal labels give each vehicle's range and azimuth rather than a box, so we take the strongest cell within a vehicle-sized window around each label.
We compare the RD plane through this cell with the range-azimuth (RA) plane rather than the AE plane, since RADIal's elevation axis spans only $-4^\circ$ to $6^\circ$ in $1^\circ$ steps, and at $10$\,dB the AE signature already covers a median of $8$ of its $11$ bins.

\Cref{tab:radial_footprint} gives the medians at $10$ and $20$\,dB below the peak.
At $10$\,dB, as for K-Radar, a target covers $5$ cells in RD against $74$ in RA, with $39.7\%$ of its power in the peak cell against $3.2\%$.
At $20$\,dB, as quoted in Sec.~4.5, it covers $13$ against $274$.
On the RA plane of each dataset, the median signature spans $6.4^\circ$ of azimuth on RADIal against $5^\circ$ on K-Radar at $10$\,dB, and $17.6^\circ$ against $10^\circ$ at $20$\,dB.

\paragraph{Target signatures.}
\Cref{fig:radial_signature} shows four targets from $11$ to $70$\,m, in highway, suburban and countryside scenes.
Both planes are cropped to $31$ range bins around the peak and drawn at the same scale, so one cell covers the same area in each.
The RD plane shows all $16$ Doppler bins and the RA plane $7.4^\circ$ of azimuth.
In these targets, the RA signature spans $6.2$ to $7.0^\circ$ of azimuth, so the cross-range it covers grows with distance, from $1.3$\,m at $11$\,m to $7.8$\,m at $70$\,m.
In the camera image, it is narrower than the vehicle at $11$ and $24$\,m but about three vehicle widths wide at $45$ and $70$\,m.

\begin{table}[tb]
\centering
\small
\setlength{\tabcolsep}{4pt}
\begin{tabular}{@{}lrrrrrr@{}}
\toprule
& \multicolumn{3}{c}{$10$\,dB} & \multicolumn{3}{c}{$20$\,dB} \\
\cmidrule(lr){2-4} \cmidrule(l){5-7}
Plane & Extent & $\times$\,RD & Peak (\%) & Extent & $\times$\,RD & Peak (\%) \\
\midrule
RD & 5   & 1.0  & 39.7 & 13  & 1.0  & 34.8 \\
RA & 74  & 14.8 & 3.2  & 274 & 21.1 & 2.5  \\
AE & 191 & 38.2 & 1.3  & 768 & 59.1 & 1.0  \\
\bottomrule
\end{tabular}
\caption{\textbf{Median target footprint on RADIal.}
At both depths below the peak, a target occupies a few RD cells but tens to hundreds of angle cells.
Extents are in cells, and the peak share is the fraction of the signature's power in its peak cell.}
\label{tab:radial_footprint}
\end{table}

\newlength{\radh}\setlength{\radh}{3.2cm}
\newlength{\radlw}\setlength{\radlw}{2.9cm}
\newcommand{\radrow}[6]{%
  \parbox[c]{\radlw}{\raggedleft\footnotesize\textbf{#2\,m}\\[2pt] RD: $#3$ cells\\ RA: $#4$ cells\\ Azimuth: $#5^\circ$, $#6$\,m}\hspace{4pt}%
  \raisebox{-0.5\height}{\includegraphics[height=\radh]{figures/radial_sig_r#1m_camera.png}}\hspace{4pt}%
  \raisebox{-0.5\height}{\includegraphics[height=\radh]{figures/radial_sig_r#1m_RD.pdf}}\hspace{4pt}%
  \raisebox{-0.5\height}{\includegraphics[height=\radh]{figures/radial_sig_r#1m_RA.pdf}}}

\begin{figure*}[p]
\centering
\parbox[b]{\radlw}{\mbox{}}\hspace{4pt}%
\parbox[b]{2.6087\radh}{\centering\small Camera}\hspace{4pt}%
\parbox[b]{0.5161\radh}{\centering\small RD}\hspace{4pt}%
\parbox[b]{1.1935\radh}{\centering\small RA}
\\[3pt]
\radrow{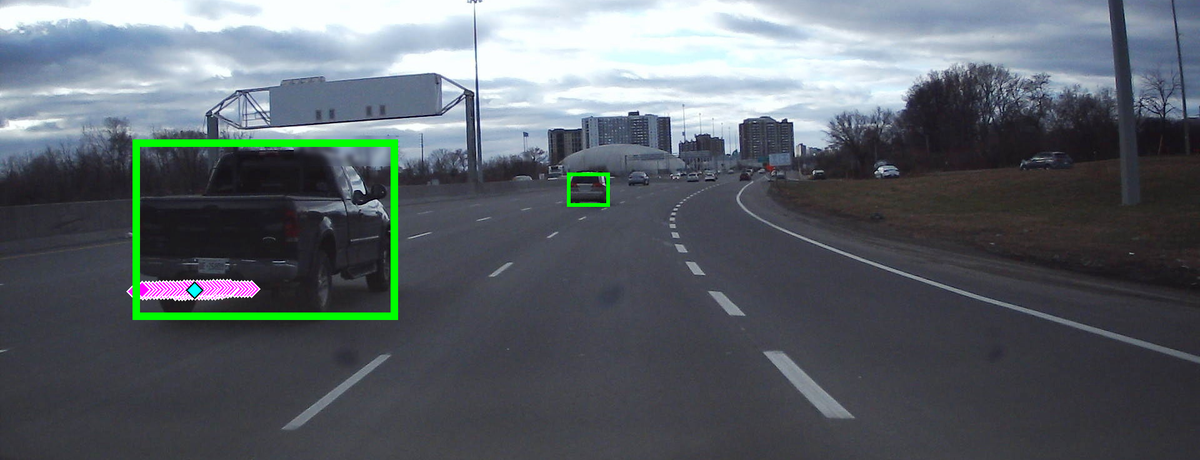}{11.0}{5}{77}{7.0}{1.3}\\[5pt]
\radrow{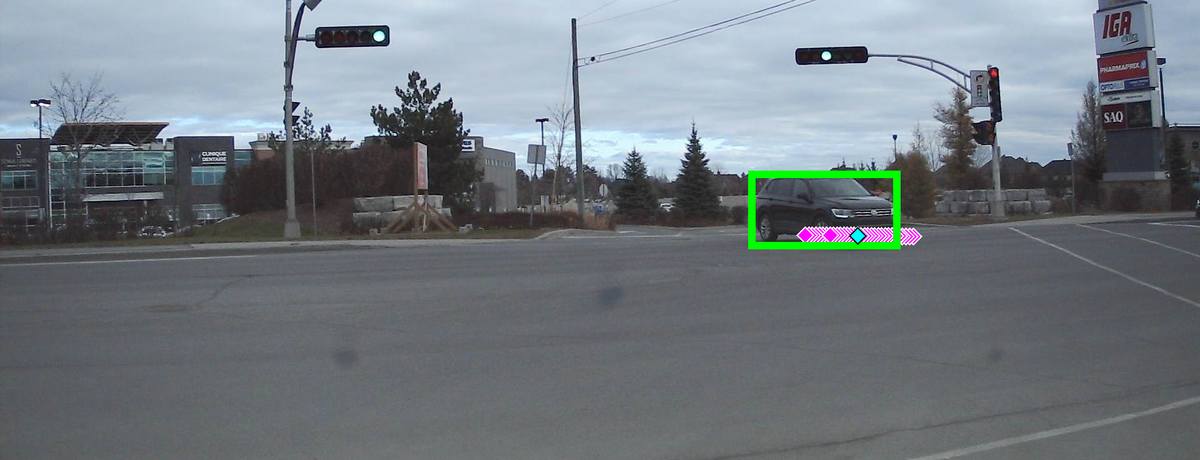}{23.9}{5}{75}{6.4}{2.7}\\[5pt]
\radrow{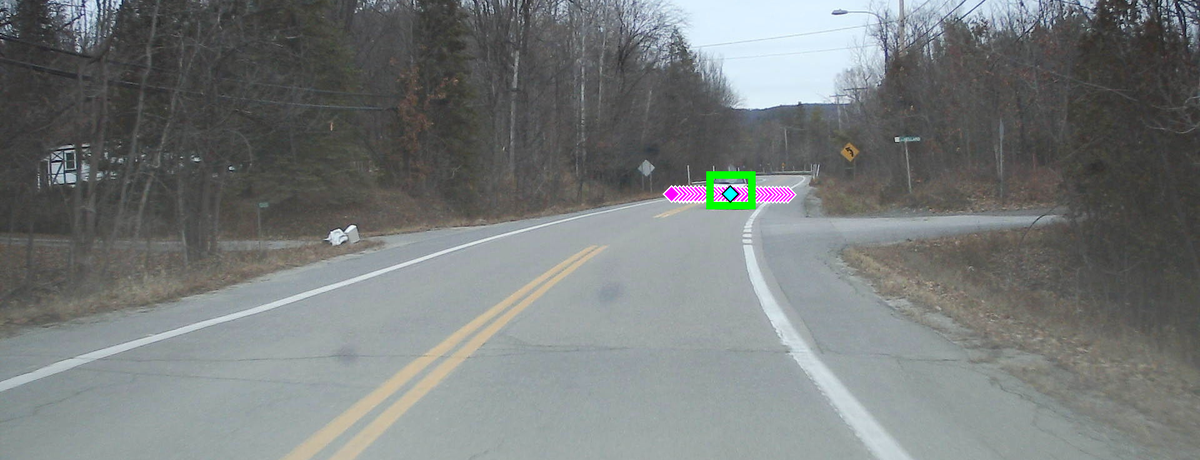}{45.0}{5}{60}{6.2}{4.9}\\[5pt]
\radrow{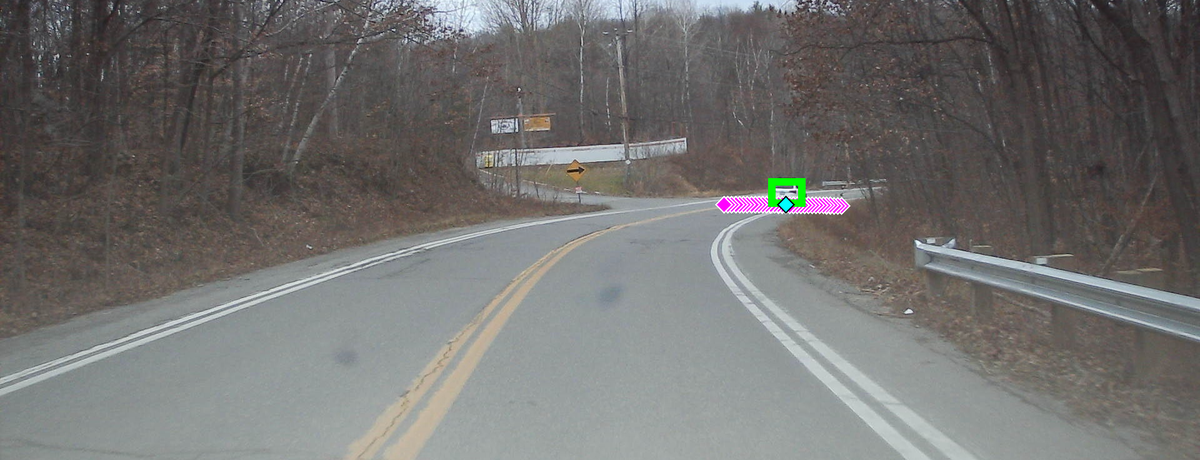}{70.1}{6}{81}{6.4}{7.8}
\caption{\textbf{A RADIal target's angle signature covers more of the scene with distance.}
In every row, the RA signature spans $6.2$ to $7.0^\circ$ of azimuth, so the cross-range it covers grows from $1.3$\,m at $11$\,m to $7.8$\,m at $70$\,m.
Labels give each signature's azimuth span at $10$\,dB and its cross-range.
Planes, outlines and camera markers are drawn as in~\cref{fig:signature_gallery}, with the RA plane in place of the AE plane.}
\label{fig:radial_signature}
\end{figure*}

\section{Qualitative results}
\label{sec:supp_qualitative}

\paragraph{Detections.}
\Cref{fig:kradar_detections,fig:radial_detections} compare RTNH on conventional and relaxed point clouds with RADE-Net and FFTRadNet on dense tensors.
On both datasets and in both views, the conventional input is a sparse set of peaks, while the relaxed input is far denser and results in overall better detection performance.

\newlength{\detw}\setlength{\detw}{4.7cm}
\newlength{\detlw}\setlength{\detlw}{0.62cm}
\newcommand{\detpanel}[5]{\parbox[b]{\detw}{%
  \begin{tikzpicture}
  \node[inner sep=0, anchor=south west] (cam) at (0,0) {\includegraphics[width=\detw]{figures/detections/#1_#2_camera}};
  \node[anchor=north west, fill=black, fill opacity=0.6, text opacity=1, text=white, inner sep=1.5pt, font=\scriptsize] at (cam.north west) {TP\,#3\enspace FP\,#4\enspace FN\,#5};
  \end{tikzpicture}\\[1pt]
  \includegraphics[width=\detw]{figures/detections/#1_#2_bev.png}}}
\newcommand{\detlabel}[2]{\makebox[\detlw][c]{\rotatebox{90}{\parbox[c]{0.8\detw}{\centering\scriptsize\textbf{#1}\\ #2}}}\hspace{2pt}}

\begin{figure*}[p]
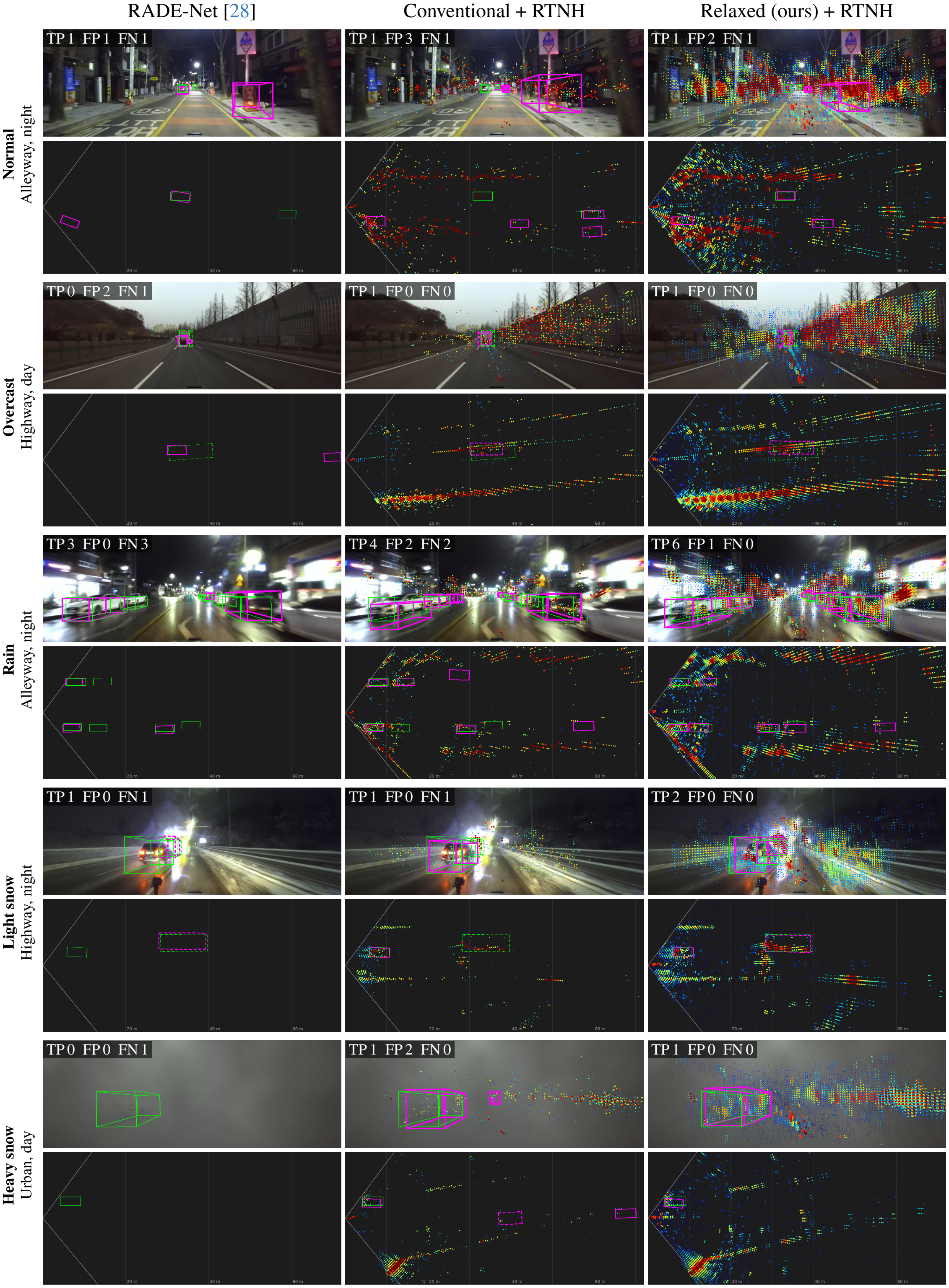

\centering
\makebox[\detlw]{}\hspace{2pt}%
\parbox[b]{\detw}{\centering\small RADE-Net~\cite{rade_net_2026}}\hspace{2pt}%
\parbox[b]{\detw}{\centering\small Conventional + RTNH}\hspace{2pt}%
\parbox[b]{\detw}{\centering\small Relaxed (ours) + RTNH}
\\[3pt]
\detlabel{Normal}{Alleyway, night}%
\detpanel{row1_normal}{rade-net}{1}{1}{1}\hspace{2pt}%
\detpanel{row1_normal}{conventional}{1}{3}{1}\hspace{2pt}%
\detpanel{row1_normal}{relaxed}{1}{2}{1}\\[3pt]
\detlabel{Overcast}{Highway, day}%
\detpanel{row2_overcast}{rade-net}{0}{2}{1}\hspace{2pt}%
\detpanel{row2_overcast}{conventional}{1}{0}{0}\hspace{2pt}%
\detpanel{row2_overcast}{relaxed}{1}{0}{0}\\[3pt]
\detlabel{Rain}{Alleyway, night}%
\detpanel{row3_rain}{rade-net}{3}{0}{3}\hspace{2pt}%
\detpanel{row3_rain}{conventional}{4}{2}{2}\hspace{2pt}%
\detpanel{row3_rain}{relaxed}{6}{1}{0}\\[3pt]
\detlabel{Light snow}{Highway, night}%
\detpanel{row4_lightsnow}{rade-net}{1}{0}{1}\hspace{2pt}%
\detpanel{row4_lightsnow}{conventional}{1}{0}{1}\hspace{2pt}%
\detpanel{row4_lightsnow}{relaxed}{2}{0}{0}\\[3pt]
\detlabel{Heavy snow}{Urban, day}%
\detpanel{row5_heavysnow}{rade-net}{0}{0}{1}\hspace{2pt}%
\detpanel{row5_heavysnow}{conventional}{1}{2}{0}\hspace{2pt}%
\detpanel{row5_heavysnow}{relaxed}{1}{0}{0}
\caption{\textbf{Detections on K-Radar test frames across weather conditions.}
Each panel shows the camera view on top and the bird's-eye view below, where range increases to the right from $0$ to $72$\,m and the grey lines mark the camera's field of view.
Green boxes are ground truth and magenta boxes are detections, dashed for buses and trucks.
Detections are drawn at a confidence of $0.3$, and the true positives (TP), false positives (FP) and missed vehicles (FN) are counted at a BEV IoU of $0.3$.
The Conventional and Relaxed panels also show the points each detector receives, colored by power from blue (weak) to red (strong) and drawn larger for stronger returns.}
\label{fig:kradar_detections}
\end{figure*}

\newcommand{\detlabelone}[1]{\makebox[\detlw][c]{\rotatebox{90}{\parbox[c]{0.8\detw}{\centering\scriptsize\textbf{#1}}}}\hspace{2pt}}

\begin{figure*}[p]
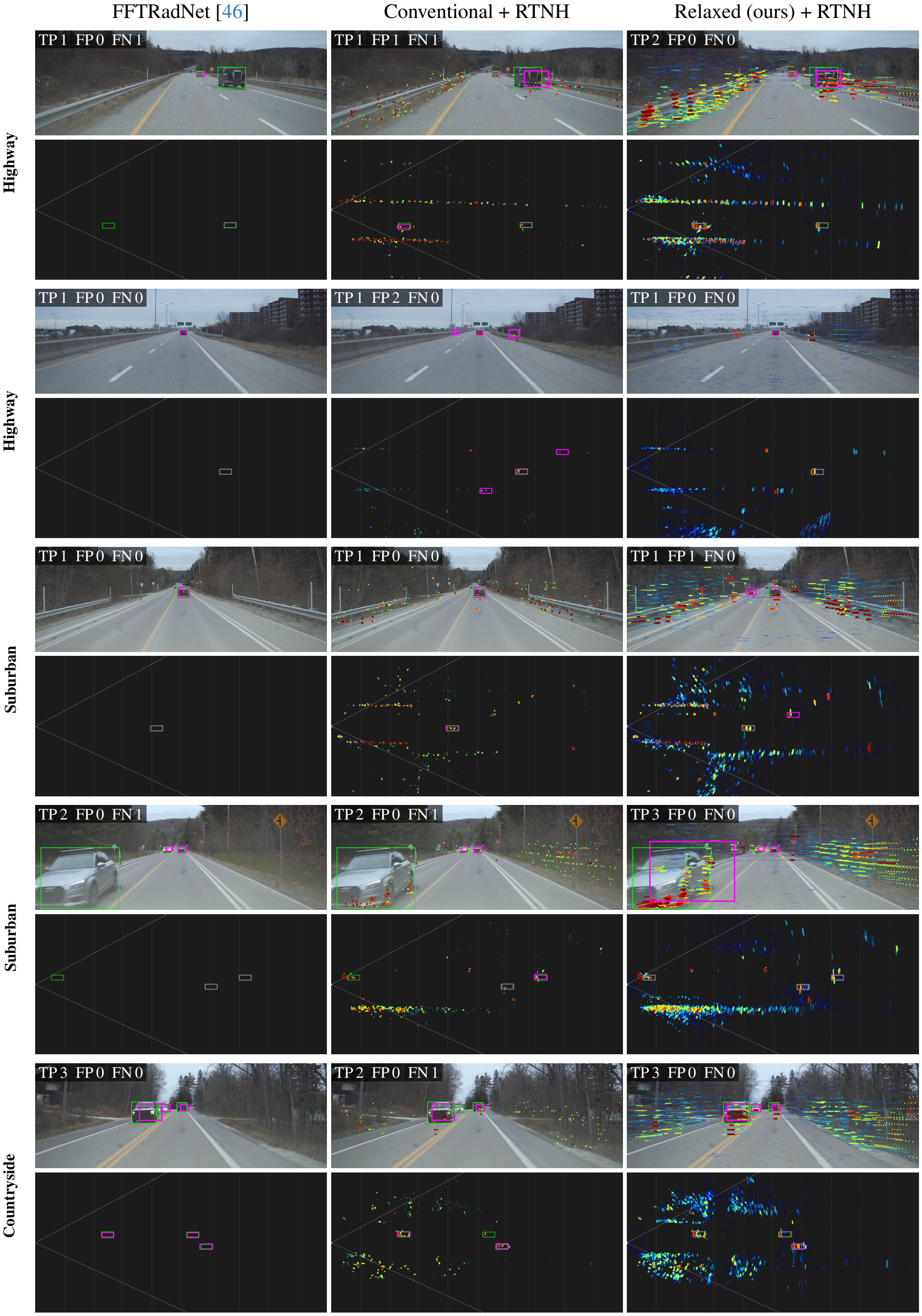

\centering
\setlength{\detw}{4.5cm}
\makebox[\detlw]{}\hspace{2pt}%
\parbox[b]{\detw}{\centering\small FFTRadNet~\cite{RADIal2022}}\hspace{2pt}%
\parbox[b]{\detw}{\centering\small Conventional + RTNH}\hspace{2pt}%
\parbox[b]{\detw}{\centering\small Relaxed (ours) + RTNH}
\\[3pt]
\detlabelone{Highway}%
\detpanel{radial_row1_highway}{fftradnet}{1}{0}{1}\hspace{2pt}%
\detpanel{radial_row1_highway}{conventional}{1}{1}{1}\hspace{2pt}%
\detpanel{radial_row1_highway}{relaxed}{2}{0}{0}\\[3pt]
\detlabelone{Highway}%
\detpanel{radial_row2_highway}{fftradnet}{1}{0}{0}\hspace{2pt}%
\detpanel{radial_row2_highway}{conventional}{1}{2}{0}\hspace{2pt}%
\detpanel{radial_row2_highway}{relaxed}{1}{0}{0}\\[3pt]
\detlabelone{Suburban}%
\detpanel{radial_row3_suburban}{fftradnet}{1}{0}{0}\hspace{2pt}%
\detpanel{radial_row3_suburban}{conventional}{1}{0}{0}\hspace{2pt}%
\detpanel{radial_row3_suburban}{relaxed}{1}{1}{0}\\[3pt]
\detlabelone{Suburban}%
\detpanel{radial_row4_suburban}{fftradnet}{2}{0}{1}\hspace{2pt}%
\detpanel{radial_row4_suburban}{conventional}{2}{0}{1}\hspace{2pt}%
\detpanel{radial_row4_suburban}{relaxed}{3}{0}{0}\\[3pt]
\detlabelone{Countryside}%
\detpanel{radial_row5_countryside}{fftradnet}{3}{0}{0}\hspace{2pt}%
\detpanel{radial_row5_countryside}{conventional}{2}{0}{1}\hspace{2pt}%
\detpanel{radial_row5_countryside}{relaxed}{3}{0}{0}
\caption{\textbf{Detections on RADIal test frames across scene types.}
Panels are drawn as in~\cref{fig:kradar_detections}, with the bird's-eye view covering $0$ to $100$\,m in range and $\pm 24$\,m laterally, well beyond the camera's field of view.
RADIal labels and detections are positions in range and azimuth, drawn in the bird's-eye view as the fixed-size boxes the evaluation builds around them.
In the camera view, ground truth is the labeled 2D box, and each detection is the outline of its box at an assumed vehicle height, so a matched detection can look offset from its ground truth.
Detections are drawn at a confidence of $0.5$, the middle of the evaluation's nine thresholds, and counted at its IoU of $0.5$.}
\label{fig:radial_detections}
\end{figure*}

\end{document}